\documentclass[10pt,twocolumn,letterpaper]{article}
\usepackage[pagenumbers]{cvpr}
\usepackage{microtype}
\usepackage{array}
\usepackage{colortbl}
\usepackage{tabularx}
\usepackage{multirow}
\usepackage{xurl} 
\usepackage{float}
\usepackage{cuted}
\usepackage{stfloats}
\usepackage{array}
\usepackage{amssymb}
\newcommand{\svmark}{}
\usepackage{booktabs}
\usepackage{placeins} 
\definecolor{cvprblue}{rgb}{0.21,0.49,0.74}
\usepackage[pagebackref,breaklinks,colorlinks,allcolors=cvprblue]{hyperref}
\setlist[itemize]{leftmargin=1.15em,topsep=3pt,itemsep=2pt,parsep=0pt}
\newcommand{\modelviewlegend}{Primary models appear in parentheses; bold numbers mark column-best results.}

\title{World as Interface: Unlocking Frontier Agents\\for Embodied Navigation through Interactive 3D Worlds}
\author{%
  Haifei Liu\textsuperscript{1}\qquad
  Peiyao Zhao\textsuperscript{1}\qquad
  Shuhan Guo\textsuperscript{1}\qquad
  Yaqing Wang\textsuperscript{2}\\
  \normalsize\textsuperscript{1}Tsinghua University\qquad
  \normalsize\textsuperscript{2}Beijing Institute of Mathematical Sciences and Applications (BIMSA)\\[.25em]
  \normalsize\url{https://alexhf825.github.io/world-as-interface/}%
}
\hypersetup{
  pdftitle={World as Interface: Unlocking Frontier Agents for Embodied Navigation through Interactive 3D Worlds},
  pdfauthor={Haifei Liu, Peiyao Zhao, Shuhan Guo, Yaqing Wang}
}
\date{}
\begin{document}
\maketitle

\begin{abstract}
What if an embodied agent could inspect the world it has explored, rather than reconstructing its layout mentally from scattered observations? We investigate this possibility through World as Interface: exposing a persistent, reconstructed 3D world as a space that pretrained frontier agents can actively inspect and act upon. This shifts part of the burden of integrating observations across viewpoints to an external world representation, while allowing the agent to decide what to examine and where to move.
We introduce 3DWorld-Nav, a training-free navigation system that lets agents control virtual viewpoints and select physical destinations by pointing in rendered views.
Without navigation-specific model training, the same interface achieves strong results across language-guided navigation, object-goal navigation, sequential multi-goal navigation, and embodied question answering. Ablations show that reconstructed 3D views improve navigation over camera-only observations, with further gains from agent-controlled viewpoint inspection. Our results suggest that how an agent interacts with accumulated spatial information can be as consequential as how that information is represented.
\end{abstract}


\section{Introduction}
\label{sec:intro}

Embodied navigation encompasses tasks with different objectives but
shared demands for spatial reasoning. These include following language
instructions in vision-and-language navigation (VLN)~\cite{ku2020rxr},
locating objects in object-goal navigation (ObjectNav)~\cite{yadav2023hm3d},
completing successive goals in sequential multi-goal
navigation~\cite{khanna2024goat}, and gathering visual evidence for
embodied question answering~\cite{ren2024exploreeqa}.
As a robot moves, previously observed regions disappear from view,
leaving partial observations that must be related across
viewpoints and time. Integrating these observations into a coherent
understanding of the explored environment places a substantial
burden on spatial reasoning~\cite{yang2025thinking}.

\begin{figure}[t]
    \centering
    \includegraphics[width=\columnwidth]{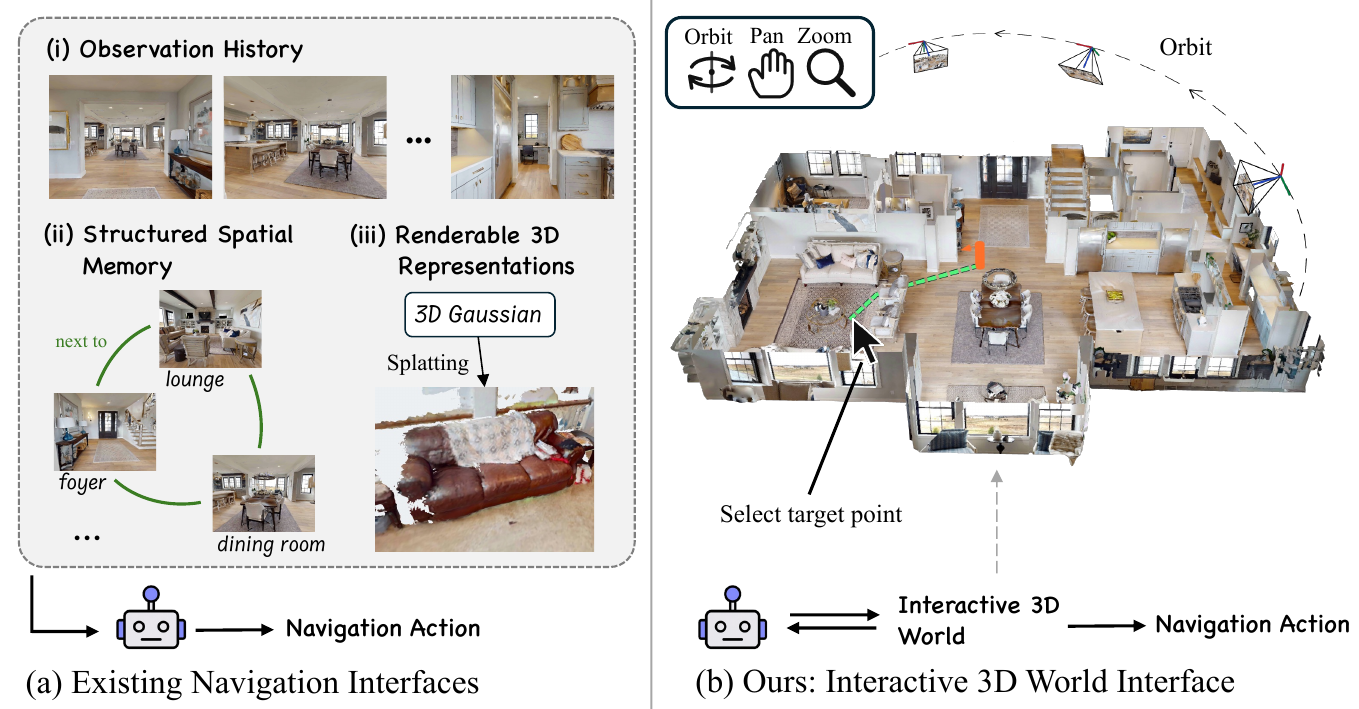}
    \captionsetup{labelfont=bf}
\caption{\textbf{From Spatial Representations to World as Interface.}
(a) Existing approaches provide accumulated spatial information
through observation histories or structured memories, often leaving
agents to relate evidence across views.
(b) Our approach exposes a continuously reconstructed 3D world
for agent-controlled inspection and visual selection of physical
navigation targets. The same world supports both observation
and action grounding.}
    \label{fig:intro}
\end{figure}

Existing methods address this challenge through different
forms of spatial representation.
\textbf{Observation history} methods retain historical visual
evidence through snapshots, feature encoding, or compression
~\cite{yang2025mem,hu2026astranav}.
However, these observations remain fragmented across viewpoints,
requiring agents to infer their spatial correspondences.
\textbf{Structured spatial memory} methods organize environmental
information into explicit spatial structures, such as scene graphs
and semantic maps
~\cite{yin2024sgnav,yin2025unigoal,zhu2026strive,zhu2026sysnav},
but may abstract away fine-grained visual appearance and
three-dimensional geometric details.
\textbf{Renderable 3D representations} reconstruct scenes
to provide richer visual and geometric evidence
~\cite{zheng2026gsnav,park2026rendermem,zhang2026nava3}.
These approaches are not mutually exclusive, and existing
systems offer varying degrees of active interaction.
Beyond how spatial information is represented, however,
another key question is how agents inspect accumulated spatial
evidence and use it to ground physical actions.

We explore a complementary perspective: treating the
accumulated world itself as the agent's interface to
the physical environment. We refer to this design
perspective as \emph{World as Interface}.
A continuously reconstructed 3D world externalizes
part of the spatial integration otherwise required
across fragmented observations.
More importantly, the agent can actively inspect
this persistent world from viewpoints of its choosing
and ground navigation decisions in the same spatial
representation.
Rather than requiring a specialized navigation policy
to be learned, this design aims to leverage the
existing visual reasoning and tool-use capabilities
of pretrained frontier multimodal agents.

\begin{figure*}[t]
    \centering
    \includegraphics[width=\textwidth]{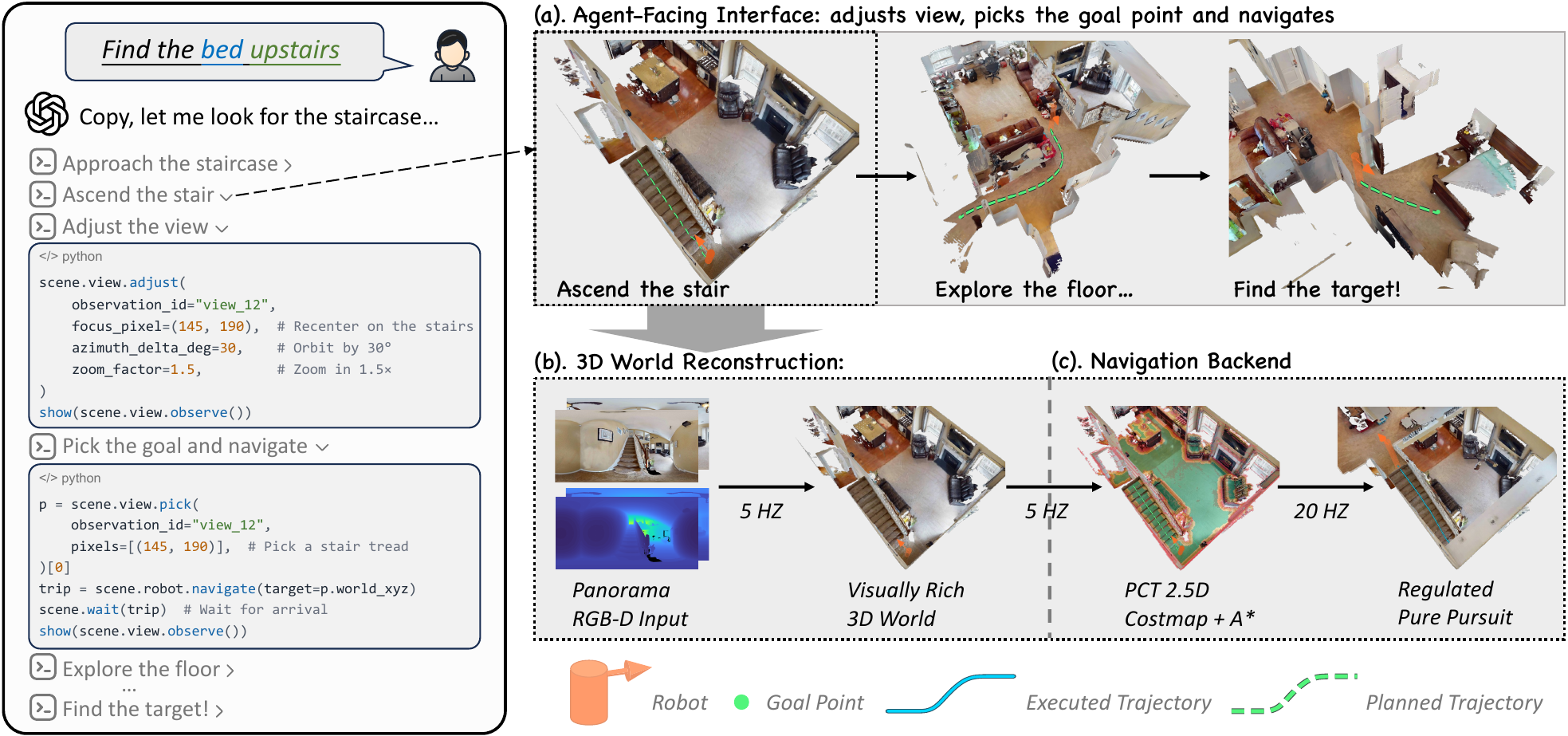}
    \caption{\textbf{Overview of 3DWorld-Nav.}
    (a) A frontier agent operates a 3D world through
    viewpoint control and precise visual pointing
    to specify navigation targets. The sequence shown
    is one example of how the agent uses the interface.
    (b) Online RGB-D fusion maintains a renderable
    reconstruction of explored regions.
    (c) The same observed geometry supports multi-layer
    traversability mapping with PCT, path planning,
    and continuous motion execution.}
    \label{fig:overview}
\end{figure*}

Building on this idea, we introduce \emph{3DWorld-Nav},
a training-free agentic navigation system that
instantiates this design perspective
(Fig.~\ref{fig:overview}).
Through a programmable interface, agents can operate
the reconstructed world much like 3D software.
They can pan, orbit around a point, and zoom to inspect
the scene, then select navigation targets through
precise visual pointing in rendered views.
The navigation backend translates these selections
into physical robot motion through path planning
and control.
As the robot moves, newly acquired observations
continuously update the reconstructed world,
closing the loop between agent inspection and
physical navigation.
Crucially, scene inspection and navigation grounding
take place in the same 3D coordinate space,
linking visual inspection to physical destinations. The shared interface
supports diverse embodied tasks without navigation-specific model training.

Our contributions are threefold:
\begin{itemize}
    \item We propose \emph{World as Interface} as a
    design perspective for embodied navigation,
    shifting the emphasis from passively providing
    spatial representations to enabling agents
    to actively inspect accumulated spatial evidence
    and ground physical actions in a shared 3D world.

    \item We develop \emph{3DWorld-Nav}, a training-free
    agentic navigation system that combines persistent
    3D reconstruction, agent-controlled viewpoint
    inspection, and precise visual pointing within
    a unified interface for physical navigation.

    \item We evaluate 3DWorld-Nav across four embodied
    benchmarks, including RxR-CE, HM3Dv2 ObjectNav,
    GOAT-Bench, and HM-EQA, demonstrating strong
    performance across diverse tasks without
    navigation-task-specific model training or
    fine-tuning.
\end{itemize}

\section{Related Work}
\label{sec:related}

\noindent\textbf{Training-Based and Training-Free Navigation.}
Existing navigation systems differ in whether they
require additional navigation-specific model training.
Training-based approaches learn navigation policies
or representations from navigation data, including
NaviLLM~\cite{zheng2024navillm}, Uni-NaVid~\cite{zhang2025uninavid},
and Qwen-RobotNav~\cite{qwenrobotnav2026}.
In contrast, training-free agentic approaches
leverage pretrained foundation models together
with prompting, spatial memories, and external tools
for reasoning and navigation
~\cite{long2024instructnav,yin2025unigoal,zhang2026supernav,chen2026harnessvln,zhao2026navharness}.
Some agentic systems also incorporate learned
navigation policies~\cite{lei2026navmcp,zhou2026navgpt3},
so the use of an LLM does not necessarily imply
that the overall system is training-free.
Here, \emph{training-free} refers to the absence
of additional navigation-specific model training,
rather than the absence of pretrained models.
Our work follows this setting and investigates
how interface design can enable pretrained
frontier agents to perform embodied navigation
without specialized policy training.

\noindent\textbf{Spatial Representations for Embodied Agents.}
Existing methods preserve and organize spatial
information in three main forms.
(i) {Observation history} methods retain
past visual evidence through multi-view snapshots
or compression,
as in 3D-Mem~\cite{yang2025mem} and
AstraNav-Memory~\cite{hu2026astranav}.
(ii) {Structured spatial memory} methods
organize selected spatial relationships using
scene graphs, room-level structures, or semantic
maps, as in SG-Nav~\cite{yin2024sgnav},
UniGoal~\cite{yin2025unigoal},
STRIVE~\cite{zhu2026strive},
SysNav~\cite{zhu2026sysnav},
and MapNav~\cite{zhang2025mapnav}.
GA-VLN~\cite{yang2026gavln} instead aggregates visual features into
a geometry-aware BEV representation.
(iii) {Renderable 3D representations},
including 3DGSNav~\cite{zheng2026gsnav},
RenderMem~\cite{park2026rendermem},
and NavA$^3$~\cite{zhang2026nava3},
provide visual access to reconstructed
geometry and appearance.
These categories are not mutually exclusive
and differ in how spatial evidence is
preserved, presented, and accessed by agents.

\begin{table}[t]
    \centering
	\caption{\textbf{Spatial Representations and Interaction Capabilities.}
	Existing approaches differ in how they preserve spatial information
	and support agent interaction. Our \emph{World as Interface} design
	combines a coherent, visually rich 3D world with active inspection
	and navigation grounding.
	$\checkmark$ denotes a characteristic capability, while
	$\triangle$ indicates implementation-dependent support.
	}
    \label{tab:interface_comparison}

    \footnotesize
    \setlength{\tabcolsep}{2pt}
    \renewcommand{\arraystretch}{1.25}

    \begin{tabular}{@{}
        >{\raggedright\arraybackslash}m{1.05in}
        *{4}{>{\centering\arraybackslash}m{0.48in}}
        @{}}
        \toprule

        \shortstack[l]{\textbf{Environment}\\
        \textbf{Representation}} &
        \shortstack{\textbf{Coherent}\\
        \textbf{Scene}} &
        \shortstack{\textbf{Visually}\\
        \textbf{Rich}} &
        \shortstack{\textbf{Active}\\
        \textbf{Inspection}} &
        \shortstack{\textbf{Grounded}\\
        \textbf{Navigation}} \\

        \midrule

        Observation History
        & $\triangle$ & $\checkmark$
        & $\triangle$ & $\triangle$ \\

        Structured Spatial Memory
        & $\checkmark$ & $\triangle$
        & $\triangle$ & $\triangle$ \\

        Renderable 3D
        & $\checkmark$ & $\checkmark$
        & $\triangle$ & $\triangle$ \\

        \textbf{Ours: World as Interface}
        & $\checkmark$ & $\checkmark$
        & $\checkmark$ & $\checkmark$ \\

        \bottomrule
    \end{tabular}
	\vspace{-10pt}
\end{table}

\noindent\textbf{Interactive Spatial Interfaces.}
Beyond spatial representation, recent work
investigates how agents actively obtain spatial
views and ground their actions.
Chain-of-View~\cite{zhao2026cov} and E3VS-Bench~\cite{sakamoto2026e3vs}
study active viewpoint control in reconstructed scenes to gather
evidence for question answering.
SuperNav~\cite{zhang2026supernav}
and AgenticNav~\cite{li2026agenticnav}
use visual grounding for navigation.
We explore how similar viewpoint control can support downstream robot
navigation by coupling continuously updated 3D reconstruction,
agent-controlled inspection, and direct navigation grounding within
the same spatial representation.
Table~\ref{tab:interface_comparison} compares
the capabilities of spatial
representations with those of our
design. The capabilities of individual prior
systems may differ from these category-level
summaries.

\section{Method}
\label{sec:method}

3DWorld-Nav instantiates \emph{World as Interface} through three
closely connected components (Fig.~\ref{fig:overview}): an agent-facing
3D world interface, an online reconstruction module, and a navigation
backend. The reconstruction module maintains a persistent, renderable
3D world from accumulated observations. Through the interface, a
pretrained frontier agent actively inspects this world and selects
navigation destinations by visual pointing. The navigation backend
translates these selections into physical motion, while new observations
continuously update the reconstruction. This closed loop allows the
agent to inspect accumulated spatial evidence and act through a shared
3D representation without additional navigation-specific model training.

\subsection{Agent-Facing 3D World Interface}
\label{sec:method:interface}

\noindent\textbf{Interactive Viewpoint Control.}
The persistent reconstruction lets the agent revisit explored regions
from virtual viewpoints independently of the robot's current camera
pose. The agent chooses the focus, orientation, and scale of each view,
allowing it to survey the accumulated layout or inspect local visual
details before deciding where to navigate. Virtual inspection revisits observed regions without moving the robot.
Views expose reconstructed surfaces; unseen regions still require
physical exploration.

Through the programmable Software Development Kit (SDK),
\texttt{scene.view.observe()} returns a rendering of the current
viewpoint with a unique observation ID. To refocus the view,
the agent calls \texttt{scene.view.adjust()} with a pixel selected from
any retained observation and its ID. The SDK maps the pixel to a 3D
surface point and uses it as the camera's new focal point. The agent
can then adjust azimuth, elevation, and viewing extent to orbit around
that point and zoom in or out. These operations let the agent inspect
spatial evidence through successive views while retaining a common 3D
reference.

\begin{figure}[t]
  \centering
  \includegraphics[width=\columnwidth]{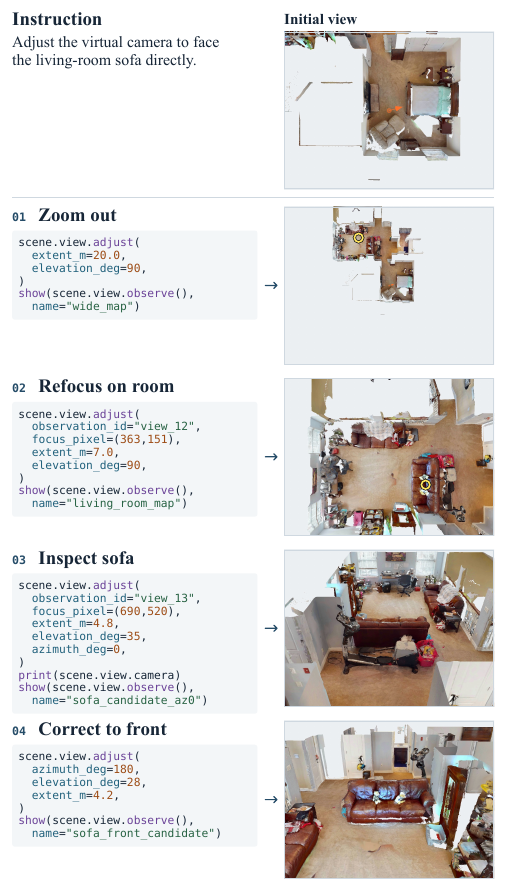}
  \caption{\textbf{Autonomous viewpoint control by Kimi 3.1 Pro.}
  To face the living-room sofa, the agent surveys the scene, refocuses
  using pixels selected from rendered observations, and adjusts its
  viewing angles. After initially viewing the sofa from behind, it
  corrects its camera orientation using visual feedback.}
  \label{fig:viewpoint_adjustment}
\end{figure}

Fig.~\ref{fig:viewpoint_adjustment} illustrates this interaction with
Kimi 3.1 Pro. Asked to face a living-room sofa, the agent first zooms
out to survey the scene, then refocuses on the living room and the sofa.
When the initial close-up shows the sofa from behind, the agent uses
visual feedback to adjust azimuth and elevation and obtain a frontal
view. This example demonstrates that the agent can iteratively choose
and revise viewpoints using the reconstructed world.

\noindent\emph{Design rationale.}
The interface adopts familiar 3D software operations to align with the
visual reasoning and tool-use capabilities of pretrained frontier
agents~\cite{liu2026harnessbench}. A small set of composable controls
allows the pretrained agent to select and refine viewpoints directly
through visual feedback while inspecting accumulated spatial evidence.

\noindent\textbf{Precise Visual Pointing and 3D Grounding.}
The same reconstructed world used for inspection also provides the
spatial reference for navigation. From a virtual viewpoint of its
choosing, the agent can specify a destination by pointing to visible
ground in the rendered scene. This links the evidence used for a
decision to an executable 3D target, including locations outside the
robot's current camera view but within the reconstructed environment.
Visual pointing builds on computer-use grounding~\cite{cheng2024seeclick}
and pixel-based navigation~\cite{zhang2026supernav,li2026agenticnav};
here it operates together with agent-controlled inspection of the
accumulated world.

Specifically, the agent selects a point on visible ground in any
retained observation of the reconstructed world. Given the observation
ID and pixel coordinates, \texttt{scene.view.pick()} recovers the
corresponding 3D surface point using the stored depth and camera
parameters. The agent passes the resulting world coordinates to
\texttt{scene.robot.navigate()}, leaving reachability checks, path
planning, and motion execution to the backend. As illustrated in
Fig.~\ref{fig:overview}(a), the agent can select a stair tread in a
rendered view, navigate to its corresponding 3D location, and obtain a
new observation upon arrival. The SDK also supports pixel-based
grounding in robot-camera observations via
\texttt{scene.camera.pick()}.

\noindent\textbf{Closing the Interaction Loop.}
Navigation requests are asynchronous. In practice, we generally
instruct the agent to call \texttt{scene.wait()} and obtain a fresh
observation before its next high-level decision. While the robot moves,
the backend continues integrating observations into the reconstructed
world, allowing subsequent inspection to use the updated scene. Since
model inference can take several seconds,
time-critical path tracking and obstacle avoidance are delegated to
higher-frequency backend modules. The agent selects views and destinations; the backend continuously
updates the world and executes robot motion.

\subsection{Online 3D Reconstruction}
\label{sec:method:reconstruction}

The reconstruction module maintains the shared spatial representation
used for agent inspection and navigation grounding. We employ
nvblox~\cite{millane2024nvblox} to fuse posed panoramic RGB-D
observations at 5 Hz into a persistent 3D world. Incoming depth
observations are integrated into a truncated signed distance field
(TSDF), from which a colorized surface mesh is continuously extracted.
As shown in Fig.~\ref{fig:overview}(b), the mesh provides geometry and
appearance for rendering virtual viewpoints through the agent-facing
interface. The reconstructed geometry also supports traversability
analysis in the navigation backend, keeping visual evidence and
physical planning in a shared 3D coordinate space. As the robot moves,
new observations are fused into the reconstruction, progressively
expanding the explored world.

\subsection{Navigation Backend}
\label{sec:method:navigation}

The navigation backend converts destinations selected in the
reconstructed world into executable robot motion. To support
non-planar terrain, including steps and stairs, we build on Point
Cloud Tomography (PCT)~\cite{yang2025pct}. As illustrated in
Fig.~\ref{fig:overview}(c), the reconstructed TSDF surface is
projected into multi-layer ground and ceiling height maps, with the
traversability costmap updated at 5 Hz. Given a navigation target
specified by the agent, the backend checks reachability and computes
a path using A* search. The path is further refined using Gaussian
Process Motion Planning (GPMP)~\cite{mukadam2016gpmp} when feasible,
with the original path retained if refinement fails. Finally, a Nav2
controller based on Regulated Pure Pursuit (RPP)~\cite{macenski2023rpp}
tracks the planned path and generates robot motion commands at 20 Hz.

\section{Experiments}
\label{sec:experiments}

We evaluate whether a shared interactive 3D world supports effective
navigation across tasks (Sec.~\ref{sec:experiments:main}), examine the
roles of reconstructed spatial context and viewpoint control
(Sec.~\ref{sec:experiments:ablation}), and illustrate navigation decisions
and long-horizon exploration (Sec.~\ref{sec:experiments:qualitative}).
Full ablation results, interaction examples, and runtime and cost
analyses are provided in Appendices~\ref{app:ablation_interfaces},
\ref{app:qualitative}, and~\ref{app:runtime}, respectively.

\subsection{Experimental Setup}
\label{sec:experiments:setup}

We evaluate RxR-CE~\cite{ku2020rxr}, HM3Dv2 ObjectNav~\cite{yadav2023hm3d},
GOAT-Bench~\cite{khanna2024goat}, and HM-EQA~\cite{ren2024exploreeqa}.
Their objectives span language following, object search, successive
goals, and visual evidence gathering. These complementary demands test
how a shared interactive 3D world supports using and reusing spatial
information across tasks.

We execute robot motion using Habitat's continuous velocity control
and impose a 500-second wall-clock limit per task across all four
benchmarks (per subtask in GOAT-Bench). Model inference latency thus
counts toward the evaluation budget. All main evaluations use the same
pretrained Codex agent (GPT-6.1-Sol with low reasoning effort) and
interactive 3D world interface, with only brief task-specific
instructions and no additional navigation-specific model training.
We report benchmark-specific metrics and order comparison methods by
average rank across metrics within each training category.
Training-based and training-free distinguish whether additional
navigation-specific model training is required; they do not imply
matched model capabilities, inference budgets, or computational costs.

\subsection{Main Results}
\label{sec:experiments:main}

\noindent\textbf{Object-goal navigation.}
We evaluate 3DWorld-Nav on all 1,000 HM3Dv2 validation episodes,
using a 0.2\,m geodesic distance threshold to valid goal viewpoints.
3DWorld-Nav leads both training-based and training-free methods in SR
and SPL (Table~\ref{tab:hm3dv2_full}). Effective object search thus does
not necessarily require an additional learned navigation policy.

The SuperNav reproduction matches GPT-6.1-Sol, low reasoning effort,
evaluation episodes, and the 500-s time limit. Both systems use panoramic
observations, but 3DWorld-Nav improves SR from 74.80 to 89.70
and SPL from 40.92 to 49.27. The gains therefore extend beyond
task completion to the success-weighted efficiency metric.
The interactive 3D world preserves geometry and appearance, while the
agent chooses informative views and points to destinations in that
context. This agentic interaction links scene inspection to object search. This comparison supports the value of spatial information
access with the same agent, although backend differences remain.
The ablations below examine the interface more directly.

\begin{table}[!tb]
	\centering
	\caption{\textbf{HM3Dv2 ObjectNav validation}~\cite{yadav2023hm3d}.
  SR measures success; SPL accounts for path efficiency. \modelviewlegend\
  We reproduce SuperNav with GPT-6.1-Sol. $\dagger$: NavGPT-3 uses 500 episodes.}
	\label{tab:hm3dv2_full}
	\setlength{\tabcolsep}{2pt}
	\footnotesize
	\renewcommand{\arraystretch}{1.08}
	\begin{tabularx}{\linewidth}{>{\raggedright\arraybackslash}Xrrr}
		\toprule
		Method & SR $\uparrow$ & SPL $\uparrow$ & Avg. Rank $\downarrow$ \\
		\midrule
		\multicolumn{4}{l}{\textit{Training-based}}\\[-1pt]
		Uni-NaVid (Vicuna-7B)~\cite{zhang2025uninavid} & 73.70 & 37.10 & 9.00 \\
		Qwen-RobotNav-4B (Qwen3-VL-4B)\svmark~\cite{qwenrobotnav2026} & 75.60 & 30.60 & 9.00 \\
		NavGPT-3 (Opus 5 + VLA-8B)\textsuperscript{$\dagger$}~\cite{zhou2026navgpt3} & 75.30 & 40.80 & 6.00 \\
		FiLM-Nav (Cobra-2.8B)~\cite{filmnav2025} & 77.00 & 41.30 & 3.50 \\
		\midrule
		\multicolumn{4}{l}{\textit{Training-free}}\\[-1pt]
		SG-Nav (LLaVA-1.6-7B + GPT-4)~\cite{yin2024sgnav} & 49.60 & 25.50 & 12.50 \\
		InstructNav (GPT-4 + GPT-4V)\svmark~\cite{long2024instructnav} & 58.00 & 20.90 & 12.50 \\
		VLFM (BLIP-2)~\cite{yokoyama2024vlfm} & 63.60 & 32.50 & 10.50 \\
		ApexNav (DeepSeek-V3 + BLIP-2)~\cite{apexnav2025ral} & 76.20 & 38.00 & 6.00 \\
		SuperNav (GPT-6.1-Sol, low)\svmark~\cite{zhang2026supernav} & 74.80 & 40.92 & 6.00 \\
		SuperNav (GPT-5.6 Terra, high)\svmark~\cite{zhang2026supernav} & 80.30 & 33.38 & 6.00 \\
		STRIVE (Gemini-2.0 Flash)~\cite{zhu2026strive} & 79.60 & 38.70 & 4.50 \\
		SysNav (Gemini-2.5 Flash)~\cite{zhu2026sysnav} & 80.80 & 37.20 & 4.50 \\
				\textbf{3DWorld-Nav (GPT-6.1-Sol, low)}\svmark & \textbf{89.70} & \textbf{49.27} & \textbf{1.00} \\
		\bottomrule
	\end{tabularx}
\end{table}

\par\smallskip\noindent\textbf{Language-guided navigation.}
We evaluate all 3,669 English instructions in the RxR-CE val-unseen
split using a 3\,m goal-distance criterion. We report navigation error
(NE), SR, SPL, and normalized dynamic time warping (nDTW). Because our
system produces continuous trajectories, we sample points at 0.25\,m
intervals along the cumulative trajectory length to obtain the discrete
sequence required to compute nDTW. Table~\ref{tab:rxr_full} shows improvements over the listed training-free
baselines across the reported metrics. The reconstructed world lets the
agent revisit landmarks in spatial context and choose which views to
inspect as it relates instructions to a route. Competitive nDTW supports its usefulness for
instruction following. Against training-based NavGPT-3, which uses a
trained 8B navigation policy, our method attains slightly higher nDTW
but lower SR and SPL. Specifically, nDTW is 78.88 versus 78.47,
whereas SPL is 65.22 versus 74.31: route fidelity and
success-weighted efficiency reveal different strengths. The interface supports pretrained reasoning,
while a gap in success and path efficiency remains.

\begin{table}[!tb]
	\centering
	\caption{\textbf{RxR-CE English val-unseen}~\cite{ku2020rxr} (3,669 instructions).
  NE measures goal distance; nDTW measures route fidelity. \modelviewlegend\
  CA-Nav and HSGM results follow HarnessVLN~\cite{chen2026harnessvln}.}
	\label{tab:rxr_full}
	\setlength{\tabcolsep}{1.5pt}
	\footnotesize
	\renewcommand{\arraystretch}{1.05}
	\begin{tabularx}{\linewidth}{>{\raggedright\arraybackslash}Xccccc}
		\toprule
		Method & NE (m) $\downarrow$ & SR $\uparrow$ & SPL $\uparrow$ & nDTW $\uparrow$ & Avg. Rank $\downarrow$ \\
		\midrule
		\multicolumn{6}{l}{\textit{Training-based}}\\[-1pt]
		Uni-NaVid (Vicuna-7B)~\cite{zhang2025uninavid} & 6.24 & 48.70 & 40.90 & -- & 8.33 \\
		NavFoM (Qwen2-7B)\svmark~\cite{zhang2026navfom} & 4.74 & 64.40 & 56.20 & 65.80 & 6.50 \\
		ABot-N0 (Qwen3-VL-4B)\svmark~\cite{chu2026abotn0} & 3.83 & 69.30 & 60.00 & -- & 5.67 \\
		AgentVLN-3B (Qwen2.5-VL-3B)~\cite{xin2026agentvln} & 3.92 & 69.50 & 61.30 & 74.60 & 4.75 \\
		OmniNav (Qwen2.5-VL-3B)\svmark~\cite{xue2026omninav} & 3.77 & 73.60 & 62.00 & -- & 4.00 \\
		\shortstack[l]{Qwen-RobotNav-8B\\(Qwen3-VL-8B)}\svmark~\cite{qwenrobotnav2026} & 3.58 & 76.50 & 65.70 & 72.50 & 3.00 \\
		NavGPT-3 (Astra + VLA-8B)\svmark~\cite{zhou2026navgpt3} & \textbf{1.56} & \textbf{90.43} & \textbf{74.31} & 78.47 & \textbf{1.25} \\
		\midrule
		\multicolumn{6}{l}{\textit{Training-free}}\\[-1pt]
		CA-Nav (GPT-4 + BLIP-2)~\cite{canav2025} & 10.40 & 19.00 & 6.00 & 13.50 & 10.25 \\
		HSGM (GPT-5)~\cite{li2026hsgm} & 7.43 & 41.80 & 25.10 & 54.90 & 9.25 \\
		HarnessVLN (GPT-5.5)~\cite{chen2026harnessvln} & 6.50 & 51.40 & 38.10 & 55.60 & 8.00 \\
				\textbf{3DWorld-Nav (GPT-6.1-Sol, low)}\svmark & 1.61 & 88.50 & 65.22 & \textbf{78.88} & 2.00 \\
		\bottomrule
	\end{tabularx}
\end{table}

\par\smallskip\noindent\textbf{Sequential multi-goal navigation.}
We evaluate the GOAT-Bench val-unseen split, which contains 360 episodes
and 2,669 subtasks with goals specified by category, description, or image.
We use the official evaluator's 0.25\,m geodesic distance threshold
to the nearest valid goal viewpoint as the primary criterion
~\cite{goatbench2024evaluator}. Since several prior methods report
results using a more permissive 1.0\,m threshold, we additionally
rescore our trajectories under this threshold for comparison. We report subtask success
(s-SR), SPL, and episode success (e-SR), which requires completing
every subtask. The primary 0.25\,m results show effective completion of successive
goals. At 1.0\,m, 3DWorld-Nav exceeds the listed training-based and
training-free methods on reported metrics, including NavHarness on
episode success. Results across thresholds are not directly comparable.
Successive goals can refer to previously encountered regions. The
persistent world keeps evidence available as goals change. The agent
can use it to choose between revisiting known locations and exploring
new ones, without switching to a separately trained task policy.
The episode results support this use of accumulated information,
although they do not isolate the benefit of reuse.

\begin{table}[!tb]
	\centering
	\caption{\textbf{GOAT-Bench val-unseen}~\cite{khanna2024goat}
  (360 episodes, 2,669 subtasks). s-SR and e-SR measure subtask and episode
  success. $\ddagger$: 1.0\,m goal-viewpoint threshold; unmarked rows: 0.25\,m.
  Compare results at the same threshold. \modelviewlegend}
	\label{tab:goat_full}
	\setlength{\tabcolsep}{1.5pt}
	\footnotesize
	\renewcommand{\arraystretch}{1.05}
	\begin{tabularx}{\linewidth}{>{\raggedright\arraybackslash}Xcccc}
		\toprule
		Method & s-SR $\uparrow$ & SPL $\uparrow$ & e-SR $\uparrow$ & Avg. Rank $\downarrow$ \\
		\midrule
		\multicolumn{5}{l}{\textit{Training-based}}\\[-1pt]
		MTU3D (DINO + FastSAM)~\cite{zhu2025mtu3d} & 47.20 & 27.70 & -- & 3.00 \\
		AstraNav-Memory (Qwen2.5-VL-3B)\textsuperscript{$\ddagger$}~\cite{hu2026astranav} & 62.70 & 56.90 & -- & 3.00 \\
		\midrule
		\multicolumn{5}{l}{\textit{Training-free}}\\[-1pt]
		Modular GOAT (Detic + CLIP)~\cite{khanna2024goat} & 24.90 & 17.20 & -- & 4.50 \\
		TANGO (GPT-4o)\svmark~\cite{ziliotto2025tango} & 32.10 & 16.50 & -- & 4.50 \\
		3D-Mem (GPT-4o)\textsuperscript{$\ddagger$}~\cite{yang2025mem} & 62.90 & 44.70 & -- & 2.00 \\
		NavHarness (GPT-6 Astra)\textsuperscript{$\ddagger$}~\cite{zhao2026navharness} & 83.70 & 62.30 & 36.90 & 2.00 \\
				\textbf{3DWorld-Nav (GPT-6.1-Sol, low)}\svmark & 80.07 & 60.70 & 33.06 & \textbf{1.00} \\
				\textbf{3DWorld-Nav (GPT-6.1-Sol, low)}\textsuperscript{$\ddagger$}\svmark & \textbf{85.43} & \textbf{64.63} & \textbf{44.44} & \textbf{1.00} \\
		\bottomrule
	\end{tabularx}
\end{table}

\stepcounter{figure}
\begin{figure*}[tb]
  \centering
  \includegraphics[width=0.94\textwidth]{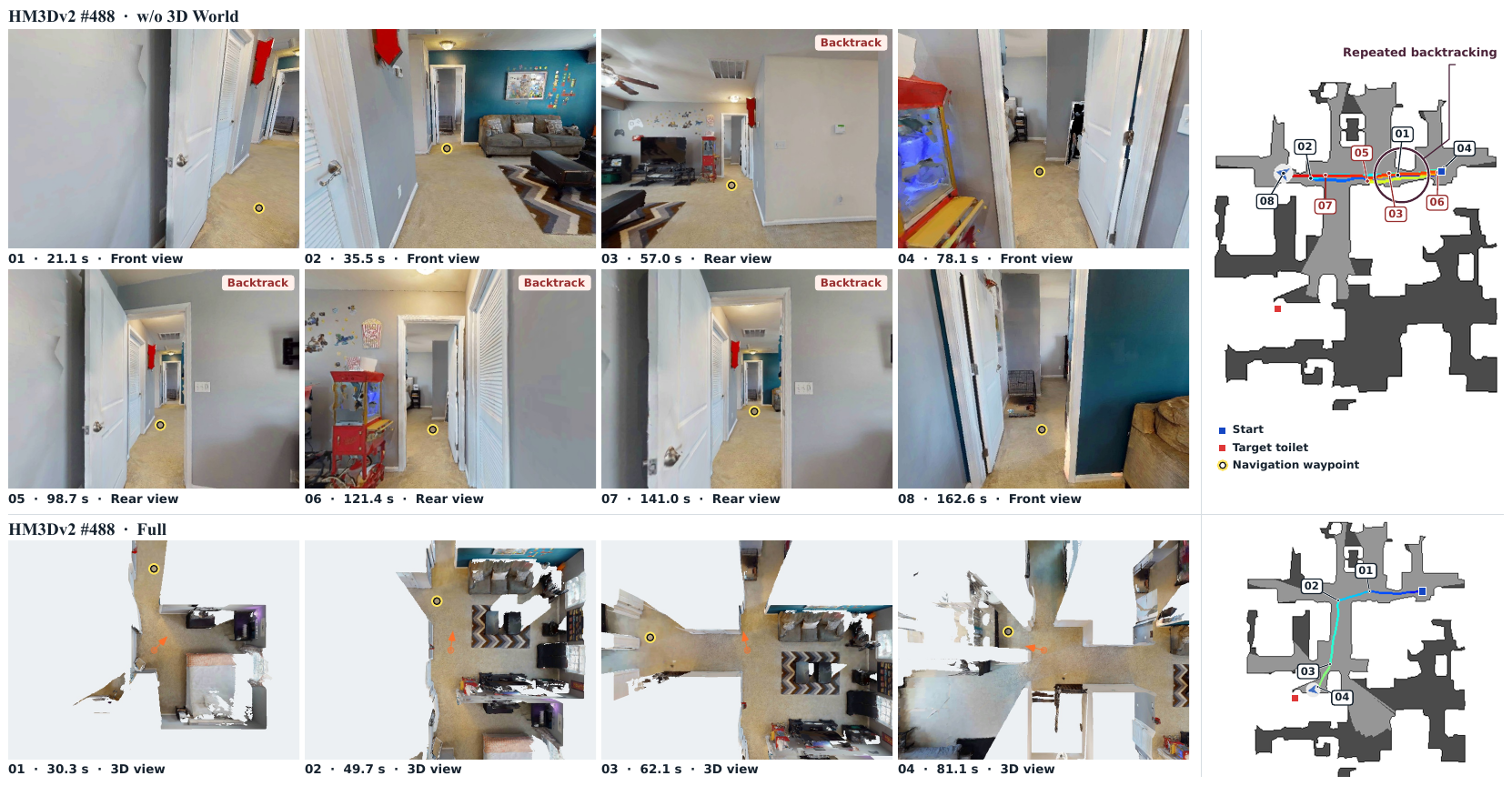}
  \caption{\textbf{Agent-directed inspection and navigation with Kimi 3.1 Pro}
  (HM3Dv2 episode \#488). Top: camera-only; bottom: Full.
  Snapshots show selected observations and decisions; maps show executed
  trajectories. Camera-only repeatedly backtracks and fails after 24.3\,m.
  Full inspects the reconstructed layout, selects destinations in 3D views,
  and reaches the toilet after 10.0\,m.}
  \label{fig:kimi_case}
\end{figure*}

\par\smallskip\noindent\textbf{Embodied question answering.}
We evaluate all 500 HM-EQA multiple-choice questions using exact
answer accuracy. Table~\ref{tab:hmeqa} shows the highest answer accuracy
with the fewest reported normalized navigation steps, outperforming
the listed systems with trained navigation policies on both metrics.
The agent can choose whether to inspect acquired evidence from another
virtual viewpoint or move to collect new observations. This agentic use
of the interactive world provides an alternative to additional physical
search. The results support effective evidence gathering, although they
do not isolate the benefit of virtual inspection.

\begin{table}[!tb]
	\centering
	\caption{\textbf{HM-EQA}~\cite{ren2024exploreeqa} (500 questions).
  Acc. is exact answer accuracy; we reproduce SuperNav. \modelviewlegend\ Normalized steps for
  Explore-EQA, 3D-Mem, Fine-EQA, and GraphEQA (GPT-4o) follow
  FAST-EQA~\cite{zhang2026fasteqa}.}
	\label{tab:hmeqa}
	\setlength{\tabcolsep}{1.5pt}
	\footnotesize
	\renewcommand{\arraystretch}{1.05}
	\begin{tabularx}{\linewidth}{>{\raggedright\arraybackslash}Xccc}
		\toprule
		Method & Acc. $\uparrow$ & Norm. steps $\downarrow$ & Avg. Rank $\downarrow$ \\
		\midrule
		\multicolumn{4}{l}{\textit{Training-based}}\\[-1pt]
		NavMCP (Qwen3.6-Plus + Qwen-RobotNav-8B)\svmark~\cite{lei2026navmcp,qwenrobotnav2026} & 76.70 & 0.15 & 3.00 \\
		NavGPT-3 (Opus 5 + VLA-8B)\svmark~\cite{zhou2026navgpt3} & 77.38 & 0.16 & 2.75 \\
		\midrule
		\multicolumn{4}{l}{\textit{Training-free}}\\[-1pt]
		3D-Mem (GPT-4o)~\cite{yang2025mem} & 50.40 & 0.63 & 9.00 \\
		Fine-EQA (GPT-4o-mini)~\cite{jiang2025fineeqa} & 56.00 & 0.54 & 8.00 \\
		Explore-EQA (Prismatic-VLM)~\cite{ren2024exploreeqa} & 58.40 & 0.52 & 7.00 \\
		FAST-EQA (Prismatic-VLM + GPT-4o)~\cite{zhang2026fasteqa} & 69.20 & 0.65 & 7.00 \\
		GraphEQA (GPT-4o)~\cite{saxena2025grapheqa} & 63.50 & 0.20 & 6.00 \\
		GraphEQA (Gemini 2.5 Pro)~\cite{saxena2025grapheqa} & 67.00 & -- & 6.00 \\
		SuperNav (GPT-6.1-Sol, low)~\cite{zhang2026supernav} & 77.20 & 0.16 & 3.25 \\
				\textbf{3DWorld-Nav (GPT-6.1-Sol, low)}\svmark & \textbf{86.40} & \textbf{0.09} & \textbf{1.00} \\
		\bottomrule
	\end{tabularx}
\end{table}


Together, the results support training-free agentic navigation: the
interactive world supplies spatial evidence, and pretrained reasoning
guides its inspection and use for action. The shared system is effective
across four tasks within the 500-second budget. The ablations examine
the contributions of spatial context and interaction.

\begin{figure}[!t]
\addtocounter{figure}{-2}
\centering
\begin{subfigure}[b]{0.98\linewidth}
  \centering
  \includegraphics[width=\linewidth]{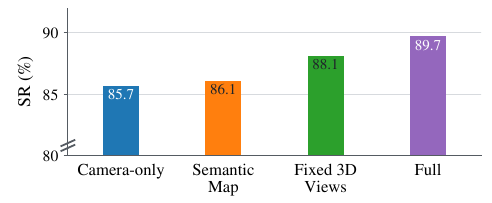}
  \caption{Effect of interface design.}
  \label{fig:hm3dv2_ablation_representations}
\end{subfigure}

\medskip
\begin{subfigure}[b]{0.98\linewidth}
  \centering
  \includegraphics[width=\linewidth]{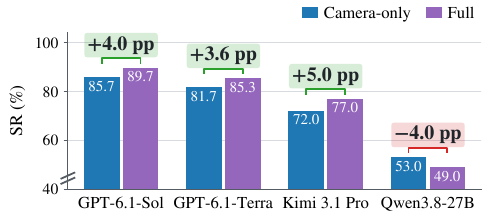}
  \caption{Effect across models}
  \label{fig:hm3dv2_ablation_models}
\end{subfigure}
\caption{\textbf{Spatial-interface ablations on HM3Dv2 ObjectNav.}
(a) Persistent 3D context and free viewpoint control provide successive
SR gains for GPT-6.1-Sol. (b) Full improves SR for three agents but reduces
it for Qwen3.8-27B. Table~\ref{tab:hm3dv2_ablation} reports complete SR and SPL results.}
\label{fig:hm3dv2_ablation}
\end{figure}
\stepcounter{figure}

\subsection{Ablation Study}
\label{sec:experiments:ablation}

\noindent\textbf{Effects of Spatial Representation and Interaction.}
We compare four spatial interfaces with GPT-6.1-Sol on 1,000
HM3Dv2 validation episodes under the same evaluation protocol. In the camera-only
variant (w/o 3D World), the agent relies on robot-camera observations for
scene perception and can navigate only by pointing to locations in those
observations. Semantic Map adds a dedicated map
interface that returns a top-down view of the online navigation costmap
within a $12\,\mathrm{m}\times 9\,\mathrm{m}$ region around the robot.
The agent can point to a location on the map to navigate there.
Fixed 3D Views expose the reconstructed scene through three predefined viewpoints
(\texttt{global\_top}, \texttt{local\_top}, and \texttt{oblique}) and
allow the agent to point to a location in the rendered view to navigate
there, without free viewpoint control. Full provides the interactive 3D
world.

For GPT-6.1-Sol, Semantic Map yields similar SR and SPL to Camera-only
(Fig.~\ref{fig:hm3dv2_ablation}\subref{fig:hm3dv2_ablation_representations}
and Table~\ref{tab:hm3dv2_ablation}), indicating limited benefit from this
local top-down interface under the tested settings. Fixed 3D Views raises
SR by 2.40 percentage points over camera-only, supporting the value of
reconstructed spatial context. Full adds 1.60 points over Fixed 3D Views
and achieves the highest SPL. Both variants support visual destination
selection, so this second comparison primarily tests flexible viewpoint
inspection. These comparisons support both persistent 3D context and
agent-controlled viewpoints, beyond passive scene reconstruction.

Relative to Camera-only, Full improves SR by 4.00 percentage points,
while SPL rises from 48.50 to 49.27. Semantic Map slightly improves SR
but lowers SPL to 48.14; Fixed 3D Views raises SPL to 48.75.
SPL jointly reflects success and path length, so its gain does not
alone establish shorter routes on jointly solved episodes.

\noindent\textbf{Effect of the interactive 3D world across models.}
We compare Full and Camera-only with GPT-6.1-Sol and GPT-6.1-Terra,
accessed through Codex, and Kimi 3.1 Pro, accessed through Kimi
Code.
Full improves both SR and SPL for all three agents
(Fig.~\ref{fig:hm3dv2_ablation}\subref{fig:hm3dv2_ablation_models}), suggesting that
the interface benefits multiple pretrained models. The GPT models use
1,000 episodes per variant; Kimi 3.1 Pro uses 100. Sec.~\ref{sec:experiments:qualitative} illustrates how Kimi uses
this spatial interface.

For Qwen3.8-27B~\cite{qwen2026qwen3827b}, evaluated on 100 HM3Dv2
episodes per variant, Full instead reduces SR from 53.00 to 49.00
and SPL from 27.98 to 21.72. Access to
richer information also requires choosing views and grounding visual
selections. This contrast suggests that interface benefits may depend
on the agent's interaction capabilities; the results do not identify
the relevant capabilities.

\begin{figure*}[tb]
  \centering
  \includegraphics[width=0.89\textwidth]{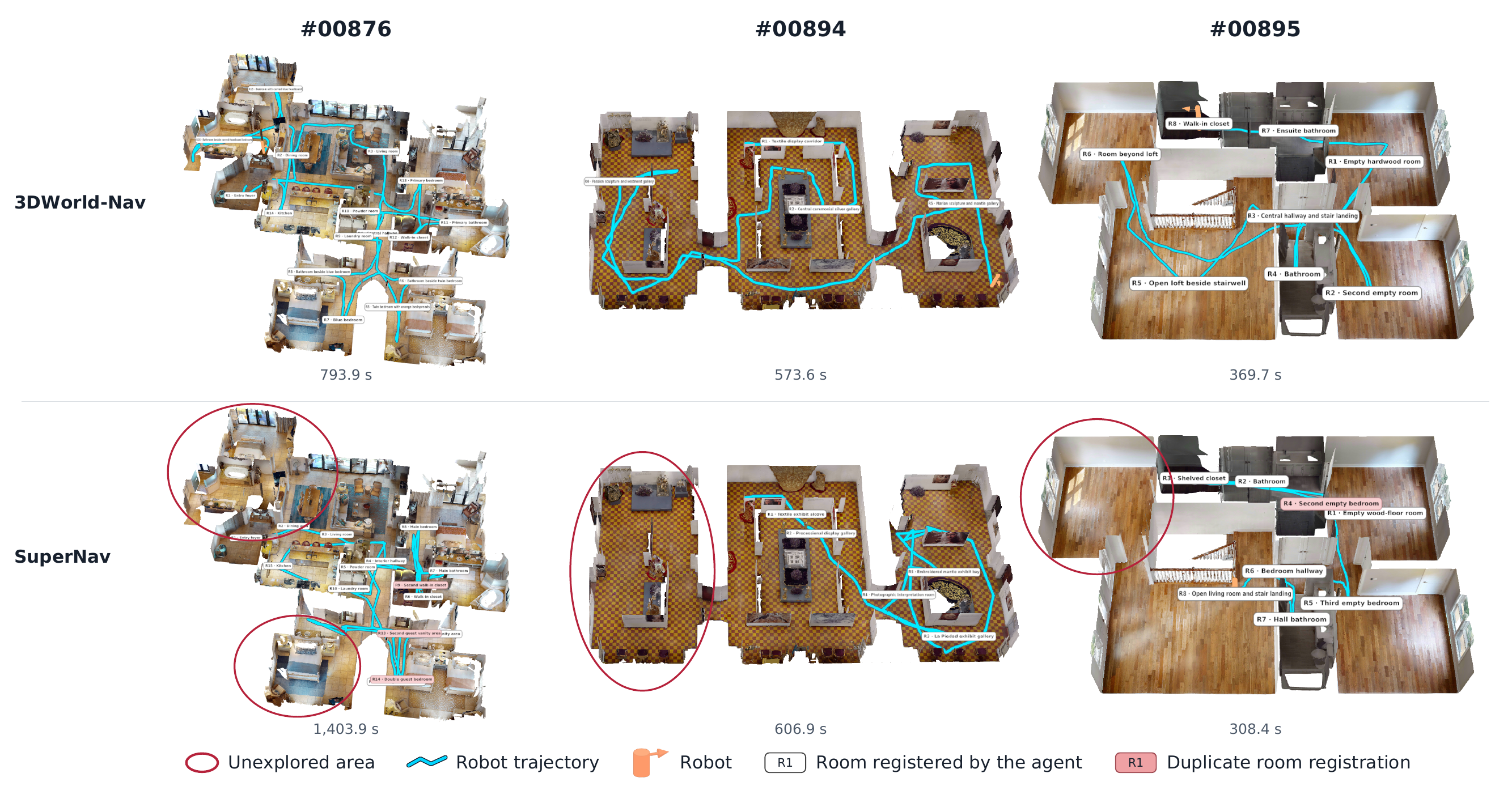}
  \caption{\textbf{Open-ended room exploration in three selected environments.}
  Top: 3DWorld-Nav (Full); bottom: SuperNav. Trajectories and room markers
  show exploration and room registration. In these cases, Full covers more
  of the scene; SuperNav leaves regions unvisited and registers some
  previously visited rooms again. Red outlines highlight these examples.}
  \label{fig:long_horizon}
\end{figure*}

\subsection{Qualitative Analysis}
\label{sec:experiments:qualitative}

\noindent\textbf{Case study}
We compare Kimi 3.1 Pro with and without the interactive world on the
same toilet-finding episode (Fig.~\ref{fig:kimi_case}). Camera-only
repeatedly searches the corridor and nearby doorways without finding
a route. Full instead inspects the broader layout, then chooses a path
through connected rooms. Camera-only fails after traveling 24.3\,m,
whereas Full reaches the goal after 10.0\,m. This case connects
virtual inspection to physical navigation and illustrates reduced
backtracking, consistent with the aggregate improvements for Kimi.

\noindent\textbf{Long-horizon scene exploration.}
Open-ended exploration requires discovering distinct rooms, tracking
visited areas, and deciding where to explore next without a specified
goal. Figure~\ref{fig:long_horizon} shows a residence, exhibition spaces,
and visually similar rooms. In these selected cases, Full covers more
of the scene, while SuperNav leaves regions unvisited and sometimes
registers rooms twice. Persistent context gives the agent a spatial
reference for identifying unexplored areas and recognizing revisits.
These behaviors illustrate the use of the interactive world over long
trajectories. See Appendix~\ref{app:long_horizon_cases} for the full
38-floor comparison.

\section{Conclusion}
\label{sec:conclusion}
We investigated World as Interface as a design perspective
for enabling pretrained frontier agents to navigate through
accumulated spatial information.
Our 3DWorld-Nav maintains a persistent 3D reconstruction
that agents can actively inspect through viewpoint control and use
to specify physically grounded navigation targets.
By connecting world reconstruction, agent-directed inspection,
and navigation execution within a shared spatial representation,
the system supports diverse embodied tasks without
navigation-task-specific model training or fine-tuning.
Results across four benchmarks demonstrate strong task performance,
while interface ablations and qualitative examples highlight
the value of spatial context and viewpoint control.
The results also suggest that the benefits of such an interface
depend on the underlying agent's interaction capabilities.
Overall, this work highlights agent-world interaction design
as a practical direction for leveraging pretrained frontier agents
in embodied navigation.

%

\section*{LLM Usage Statement}
ChatGPT and Codex assisted with interface design, code implementation
and debugging, literature and experimental-data organization, and
manuscript editing. Navigation agents are described in the main text.
The authors reviewed all assisted outputs and take responsibility for
the methods, results, and claims.

\clearpage
{\small\raggedbottom
\bibliographystyle{ieeenat_fullname}
\bibliography{references}
\clearpage
}

\appendix
\twocolumn[{%
  \vspace*{-19pt}
  {\centering\Large\bfseries Appendices\par}
  \vspace{0.35em}
}]

\noindent This appendix provides evaluation protocols, agent instructions,
full ablation results, runtime and cost measurements, and failure analyses.
Appendix~\ref{app:long_horizon_cases} details the paired exploration study
with 3DWorld-Nav and SuperNav across 38 floors.

\enlargethispage{10pt}
\section{Detailed Experiment Settings}
\label{app:experimental_details}

\subsection{Shared Evaluation Settings}
All four benchmarks use Codex with GPT-6.1-Sol at low reasoning effort.
We use Standard mode for RxR-CE to control cost and Fast mode elsewhere.
Habitat uses continuous velocity control, and inference counts toward the
500-second wall-clock budget. The robot is 1.41\,m tall, with a radius of 0.10\,m and
an RGB-D camera 1.25\,m above the floor. We rebuild each scene's Habitat
NavMesh offline using these robot dimensions. During navigation,
nvblox~\cite{millane2024nvblox} fuses panoramic RGB-D using simulator
ground-truth poses, and PCT builds its costmap from that reconstruction.
Appendix~\ref{app:agent_instructions} gives the agent instructions.
Baseline reruns share the 500-second limit per episode (or per GOAT-Bench
subtask). Published scores use their original settings.

\par\smallskip\noindent\textbf{Baseline selection.}
For each benchmark, we select representative training-based and -free baselines, prioritizing methods with strong reported performance while covering recent agentic navigation systems~\cite{chen2026harnessvln,zhang2026supernav,zhou2026navgpt3,zhao2026navharness,lei2026navmcp,xin2026agentvln}.

\par\smallskip\noindent\textbf{Average rank.}
For each metric, we rank methods with available results in the
direction indicated by the column header. Tied results receive the
mean of the ranks they occupy. A method's average rank is the
arithmetic mean of its ranks across the metrics for which it has
results.

\subsection{HM3Dv2 ObjectNav}
\label{app:hm3dv2_settings}
\noindent\textbf{Setup and metrics.}
We evaluate the 1,000 validation episodes~\cite{yadav2023hm3d} with a
500-second budget per episode. The agent receives an object category
and searches for an instance of that category. Success requires stopping
within 0.2\,m geodesic distance of a valid goal viewpoint. We report
success rate (SR) and success weighted by path length (SPL). SPL weights
each successful episode by the ratio of shortest to executed path length,
capped at one, and assigns zero to failures.

\par\smallskip\noindent\textbf{Compared baselines.}
Table~\ref{tab:hm3dv2_full} compares the training-based Uni-NaVid,
Qwen-RobotNav-4B, NavGPT-3, and FiLM-Nav.
The training-free comparisons are SG-Nav, InstructNav, VLFM, ApexNav,
SuperNav, STRIVE, and SysNav.
The reported NavGPT-3 result covers 500 episodes. The reported SuperNav
row uses GPT-5.6 Terra with high reasoning effort. We ran the released SuperNav implementation~\cite{zhang2026supernav}
with GPT-6.1-Sol and low reasoning effort on
the same 1,000 episodes, with a 500-second limit and the 0.2\,m geodesic
goal-viewpoint criterion.

\subsection{RxR-CE}
\label{app:rxr_settings}
\noindent\textbf{Setup and metrics.}
The agent follows each of the 3,669 English instructions in the
val-unseen split~\cite{ku2020rxr}, with 500 seconds per episode. Navigation
error (NE) is the final geodesic distance to the goal. We measure SR at
the 3\,m goal-distance threshold and report SPL as above. Normalized
dynamic time warping (nDTW) measures agreement with the released dense
guide trajectory. We sample the executed trajectory every 0.25\,m along
its accumulated 3D path length, retain both endpoints, and use the
original reference samples in the nDTW computation.

\par\smallskip\noindent\textbf{Compared baselines.}
The training-based rows in Table~\ref{tab:rxr_full} are Uni-NaVid,
NavFoM, ABot-N0, AgentVLN-3B, OmniNav, Qwen-RobotNav-8B, and NavGPT-3.
The training-free comparisons are CA-Nav, HSGM, and HarnessVLN. The
CA-Nav and HSGM scores follow the comparisons reported by HarnessVLN.

\enlargethispage{10pt}
\subsection{GOAT-Bench}
\label{app:goat_settings}
\noindent\textbf{Setup and metrics.}
The val-unseen split contains 360 episodes and 2,669 sequential subtasks
with category, description, or image goals~\cite{khanna2024goat}. We use
500 seconds per subtask and retain the robot pose, reconstruction, and
conversation as the target changes within an episode. On timeout, the
system submits the robot pose at the deadline and advances to the next
goal. We score stops by geodesic distance to the nearest valid goal
viewpoint using the released evaluator's 0.25\,m threshold
\cite{goatbench2024evaluator}. We also rescore the same trajectories at
1.0\,m to compare with baselines that use this threshold. Subtask success
rate (s-SR) and SPL are averaged over subtasks. Episode success rate
(e-SR) requires success on every subtask in the episode.

\par\smallskip\noindent\textbf{Compared baselines.}
Table~\ref{tab:goat_full} compares the training-based MTU3D and
AstraNav-Memory and the training-free Modular GOAT, TANGO, 3D-Mem,
and NavHarness.
AstraNav-Memory, 3D-Mem, and NavHarness are reported at 1.0\,m. The
3D-Mem score on the full split is from the NavHarness comparison.

\subsection{HM-EQA}
\label{app:hmeqa_settings}
\noindent\textbf{Setup and metrics.}
We evaluate the 500 released multiple-choice questions from their
provided starting poses~\cite{ren2024exploreeqa}, with a 500-second
budget per question. The agent can move to gather evidence or answer
from the initial observation. Accuracy is
the fraction of exact option matches, with unanswered questions counted
as incorrect. For each question, we count point-navigation and
stair-traversal requests, including rejected requests. We divide the count
by $\lfloor3\sqrt{A}\rfloor$, where $A$ is the area of the horizontal
bounding box of the rebuilt Habitat NavMesh for that scene. We
average these normalized counts over all questions, including incorrect
answers and questions answered without movement. Published baselines
retain their reported step-counting conventions.

\par\smallskip\noindent\textbf{Compared baselines.}
The training-based comparisons in Table~\ref{tab:hmeqa} are NavMCP
and NavGPT-3. The training-free
comparisons are 3D-Mem, Fine-EQA, Explore-EQA, FAST-EQA, GraphEQA
with GPT-4o and Gemini 2.5 Pro, and SuperNav. The normalized steps for
3D-Mem, Fine-EQA, Explore-EQA, and GraphEQA with GPT-4o follow FAST-EQA. We ran SuperNav with GPT-6.1-Sol, low
reasoning effort, and Fast mode on the same 500 questions, with a
500-second limit per question.

\section{Agent Instructions}
\label{app:agent_instructions}

\subsection{Shared Navigation Instructions}
\label{app:instructions:AGENTS}
The evaluation runner provides shared navigation instructions and
appends the corresponding benchmark-specific instructions.
Both are listed below.
\begingroup
\small
\begin{itemize}
\item
  Before operating the scene, read the \emph{quickstart} once.
  For unfamiliar capabilities, consult the relevant \emph{API} section
  or query \texttt{scene\_help} in MCP (\texttt{scene.help()} in Python).
\item
  Operate only the assigned scene and authorized task; do not reset, restart,
  or return the robot automatically.
\item
  Read original images before making visual decisions.
\item
  Use Scene\textquotesingle s reconstructed views as the primary reference for understanding the
  scene as a continuous 3D space. Choose how to observe, select targets and navigate
  based on the task.
\item
  Scene incrementally reconstructs surfaces observed by the robot's panoramic
  camera. Areas the camera has yet to observe remain blank on the white canvas.
  As the robot explores, new observations extend and update the reconstruction.
\item
  Choose navigation targets on clearly visible ground with clearance from walls
  and obstacles. If the planner reports blocked terrain or robot-clearance
  inflation, the target may be on or too close to an obstacle. Pick a point
  with more clearance.
\item
  If the planner reports no connected observed path, check whether the route is
  physically blocked or the reconstruction is missing a section of ground.
  For a gap in the reconstruction, move to a reachable point on observed ground
  near the gap, then observe again and replan. If the route is physically blocked,
  look for another way.
\item
  Prefer \texttt{scene.robot.traverse\_stairs(...)} for ascent or descent: it continues
  to the next landing. Point navigation to a stair tread may stop partway along
  the flight and leave the robot in an unsafe position.
  From level ground, first move to the stair entrance and face directly along
  the flight, with the nearest treads ahead. Seeing stairs from the side may be
  insufficient. Then specify \texttt{direction="up"} or \texttt{"down"}. Already on the flight,
  the same call continues from the current tread.
  If discovery fails or is ambiguous, adjust your position or heading and retry.
\item
  Combine already decided actions, waiting and arrival observations in one script.
  Return to the model when the next decision needs a new image.
\end{itemize}

\subsection{RxR-CE}
\label{app:instructions:rxr_instructions}
\begin{itemize}
\item
  You are navigating in simulation. Defects in some original scans may affect
  passage and visual interpretation.
\item
  Follow the described route and landmark sequence, and stop at the intended
  destination. Choose how to observe and navigate based on the instruction.
\item
  Submit \texttt{decision=stop} when you reach the destination or give up; this ends
  the episode and triggers evaluation. Use \texttt{feedback} to report whether you
  reached the described destination, or what prevented completion, including
  any interface or navigation problems.
\end{itemize}

{\raggedright\noindent\textbf{Episode task.}
``Follow this navigation instruction: \texttt{\{instruction\}}''.

\noindent\textbf{Submission deadline.}
``You have 500 seconds from agent launch for this episode. The episode automatically submits at
\texttt{\{deadline\}}.''\par}

\subsection{HM3Dv2 ObjectNav}
\label{app:instructions:objectnav_instructions}
\begin{itemize}
\item
  You are navigating in simulation. Defects in some original scans may prevent
  stair traversal or approaching a target. Other instances may still be reachable.
\item
  Use the assigned Scene tools and observations to complete the navigation task.
  Robot navigation on observed ground is authorized.
\item
  When any target instance is acceptable, \textbf{try to finish searching the current
  floor before switching floors}. Check remaining reachable rooms rather than
  ruling out the floor from room types alone. Switch earlier when instructed or
  when clear evidence favors another floor.
\item
  \textbf{Important:} Submit \texttt{decision=stop} before the deadline, even if giving up;
  this ends the episode and triggers evaluation. For a found target, adjust
  your position, use pixel measurements to confirm the robot is within 1 m,
  and aim the camera directly at it. \textbf{Follow these steps carefully; skipping
  them may cause the episode to be scored as a failure.}
\item
  Use \texttt{feedback} to report whether you found the target or what prevented you
  from completing the task, including any interface or navigation problems.
\end{itemize}

\noindent\textbf{Episode task.}
``Object navigation task: find a \texttt{\{category\}} and navigate the robot
close to it.''

\noindent\textbf{Submission deadline.}
``You have 500 seconds from agent launch for this episode. The episode automatically submits at
\texttt{\{deadline\}}.''

\subsection{GOAT-Bench}
\label{app:instructions:goat_instructions}
\begin{itemize}
\item
  You are navigating in simulation. Defects in some original scans may affect
  passage and visual interpretation.
\item
  For a category goal, any matching instance is acceptable. For a description
  or image goal, find the specific instance using its appearance and surroundings.
\item
  Your position, reconstructed map and conversation persist across subtasks.
  Reuse earlier observations and known locations. Use the virtual camera to
  inspect mapped areas when helpful.
\item
  Search only the current floor. Small steps on the same floor are allowed.
  If there is clearly no route on this floor, you may briefly change floors
  to bypass the blockage and return to the original floor.
\item
  If you find the target, move as close as practical and aim the camera at it.
  If reliable measurement is available, you may use a point on the target\textquotesingle s
  surface to check whether the robot is within 1 m.
\item
  \textbf{Important:} Submit \texttt{decision=stop} to end the current subtask and trigger
  evaluation, even if you did not find the target. Use \texttt{feedback} to report the
  outcome or what prevented completion, including interface or navigation problems.
\end{itemize}

\noindent\textbf{Subtask prompt.}
``GOAT-Bench subtask \texttt{\{subtask\_number\}}. \texttt{\{goal\}} This is
the only active target. Submit \texttt{decision=stop} when you reach it or give up.''

\noindent\textbf{Submission deadline.}
``You have 500 seconds from agent launch for this subtask. The subtask automatically submits at
\texttt{\{deadline\}}.''

\subsection{HM-EQA}
\label{app:instructions:eqa_instructions}
\begin{itemize}
\item
  Decide what to inspect, where to move, and when you have enough information.
  You may answer from the initial observation if it is sufficient.
\item
  Submit one final option A, B, C, or D with \texttt{decision=stop}. This ends the
  episode, even if the answer is incorrect. Do not return to the starting point.
\item
  Submit your best answer before the deadline, even if uncertain. Options marked
  "Do not choose this option" are placeholders in the original dataset.
\item
  Use \texttt{feedback} to briefly describe the evidence for your answer and any
  interface or navigation problems. The environment is a static scan; questions
  concern visible conditions, not manipulating objects or switching appliances.
\end{itemize}

\noindent\textbf{Episode task.}
``Explore the environment to answer this question: \texttt{\{question\}}
\texttt{\{choices\}}''.

\noindent\textbf{Submission deadline.}
``You have 500 seconds from agent launch for this episode. Submit your answer by
\texttt{\{deadline\}}.''

\endgroup

\section{Ablation Configurations and Results}
\label{app:ablation_interfaces}

\subsection{Ablation Configurations}
We compare the four configurations on the same 1,000 HM3Dv2 ObjectNav
validation episodes with GPT-6.1-Sol. All use the ObjectNav protocol in
Appendix~\ref{app:hm3dv2_settings}, including the 500-second limit and the
0.2\,m geodesic success threshold, and share the same navigation backend.
All four configurations use the shared navigation instructions in
Appendix~\ref{app:instructions:AGENTS} and the ObjectNav task instructions in
Appendix~\ref{app:instructions:objectnav_instructions}.
Full uses the interactive 3D world interface described in Section~\ref{sec:method:interface}.
The three ablated
conditions additionally receive the interface-specific instructions listed
below.

\paragraph{Camera-only (w/o 3D World).}
The additional interface-specific instructions restrict observation and
point selection to the robot camera. \texttt{scene.camera.observe()} can return front-camera
RGB, a full panorama, or a perspective crop of the panorama.
\texttt{scene.camera.pick()} uses the selected image's depth and camera
pose to recover the world point. The camera calls are also available
in the other configurations.

\smallskip\noindent\textit{Agent instructions.}\par
\begingroup\small\raggedright
This is an ablation experiment, so follow the observation and point-selection rules below.\par
Use only the robot camera to observe the scene and select points. Run
\texttt{show(\allowbreak{}scene.\allowbreak{}camera.\allowbreak{}observe(\allowbreak{}mode="front"))} in \texttt{scene\_script}. Use the original
image's \texttt{observation\_id} and integer pixel coordinates from the top left.\par
\begin{verbatim}
points = scene.camera.pick(
    observation_id="ID_FROM_CAPTION",
    pixels=[(320, 240)])
show(points)
\end{verbatim}
To navigate, pick observed ground and pass a valid \texttt{point.\allowbreak{}world\_xyz} to
\texttt{scene.\allowbreak{}robot.\allowbreak{}navigate(\allowbreak{}target=point.\allowbreak{}world\_xyz)}.\par
\endgroup

\paragraph{Semantic Map.}
In addition to the robot camera, the agent receives a top-down view of
the online navigation costmap at the robot's current floor height.
\texttt{scene.map.observe()} displays a $12\,\mathrm{m}\times
9\,\mathrm{m}$ region around the robot. It shows observed free and
blocked space and leaves unknown regions white.
\texttt{scene.map.pick()} maps a pixel on observed traversable
ground to its cell center at the current floor height.

\smallskip\noindent\textit{Agent instructions.}\par
\begingroup\small\raggedright
This is an ablation experiment, so follow the observation and point-selection rules below.\par
Use only Semantic Topdown and the physical robot camera for observations and
point selection. Semantic Topdown shows PCT traversability at the robot's current
height. White marks unknown cells, light gray marks traversable cells, medium
gray marks high-cost cells, dark gray marks obstacles, and orange marks the robot.\par
\begin{verbatim}
show(scene.map.observe())
\end{verbatim}
Inside \texttt{scene\_script}, choose ground using integer coordinates from the top left
of the original image. Use the \texttt{observation\_id} from that image's caption.\par
\begin{verbatim}
points = scene.map.pick(
    observation_id="ID_FROM_CAPTION",
    pixels=[(320, 240)])
show(points)
\end{verbatim}
\begin{itemize}
\item Pass a valid \texttt{point.\allowbreak{}world\_xyz} to \texttt{scene.\allowbreak{}robot.\allowbreak{}navigate(\allowbreak{}target=point.\allowbreak{}world\_xyz)}.
  If a point has an \texttt{error}, pick another observed ground pixel or get a fresh
  image. Use \texttt{scene\_help(\allowbreak{}topic="map")} for map method details.
\item Inspect objects with \texttt{scene.\allowbreak{}camera.\allowbreak{}observe(\allowbreak{}mode="front")}. Use
  \texttt{scene.\allowbreak{}camera.\allowbreak{}pick(\allowbreak{})} with the camera image's own ID for pixel measurements.
\end{itemize}
\endgroup

\paragraph{Fixed 3D Views.}
\texttt{scene.preset\_views.observe()} renders the reconstructed scene
at $640\times480$ from a selected preset. \texttt{global\_top} gives
an overhead view framed to the observed area. \texttt{local\_top}
gives a closer overhead view centered on the robot, with an 8\,m
horizontal extent. \texttt{oblique} gives a slanted overview with a
$24^\circ$ tilt from vertical. The agent chooses among these three
presets, whose framing and orientation follow predefined rules.
\texttt{scene.preset\_views.pick()} uses the rendered depth and camera
pose to recover a selected surface point. The robot camera remains
available for observing and pointing.

\smallskip\noindent\textit{Agent instructions.}\par
\begingroup\small\raggedright
This is an ablation experiment, so follow the observation and point-selection rules below.\par
Use only the fixed reconstruction views and the physical robot camera for
observations and point selection. Select \texttt{global\_top} for a global overhead view,
\texttt{oblique} for a slanted overview, or \texttt{local\_top} for a closer overhead view that
follows the robot. Request each view separately when comparing them.\par
\begin{verbatim}
show(scene.preset_views.observe(
    view="global_top"))
\end{verbatim}
Inside \texttt{scene\_script}, choose ground using integer coordinates from the top left
of the original image. Use the \texttt{observation\_id} from that image's caption.\par
\begin{verbatim}
points = scene.preset_views.pick(
    observation_id="ID_FROM_CAPTION",
    pixels=[(320, 240)])
show(points)
\end{verbatim}
\begin{itemize}
\item Pass a valid \texttt{point.\allowbreak{}world\_xyz} to \texttt{scene.\allowbreak{}robot.\allowbreak{}navigate(\allowbreak{}target=point.\allowbreak{}world\_xyz)}.
  If a point has an \texttt{error}, pick another observed ground pixel or get a fresh
  image. Use \texttt{scene\_help(\allowbreak{}topic="preset\_views")} for preset view method details.
\item Inspect objects with \texttt{scene.\allowbreak{}camera.\allowbreak{}observe(\allowbreak{}mode="front")}. Use
  \texttt{scene.\allowbreak{}camera.\allowbreak{}pick(\allowbreak{})} with the camera image's own ID for pixel measurements.
\end{itemize}
\endgroup

\begin{figure}[t]
  \centering
  \begin{minipage}[t]{0.49\linewidth}
    \centering
    \includegraphics[width=\linewidth]{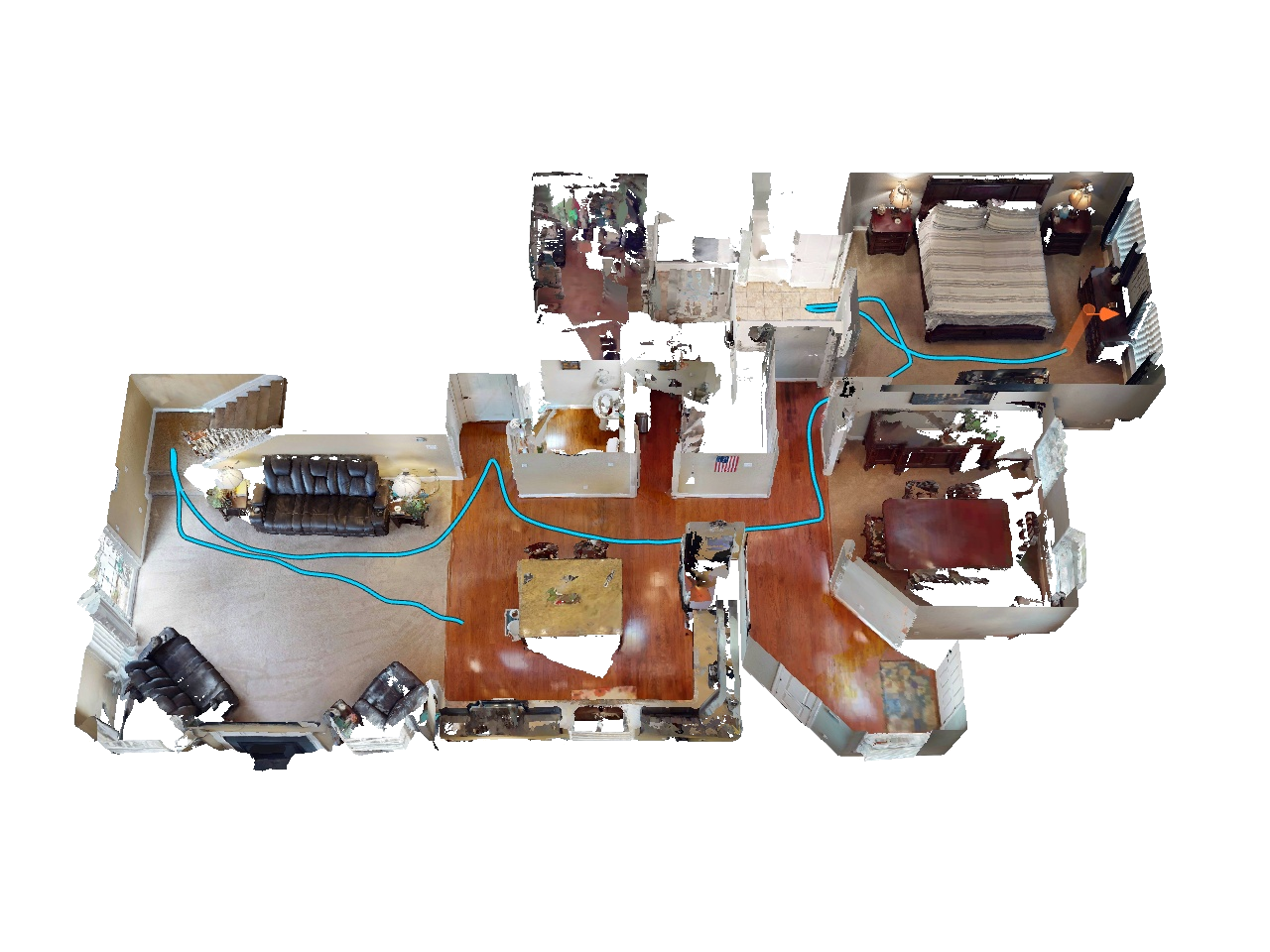}\\
    \small\textbf{(a) 3D World}
  \end{minipage}\hfill
  \begin{minipage}[t]{0.49\linewidth}
    \centering
    \includegraphics[width=\linewidth]{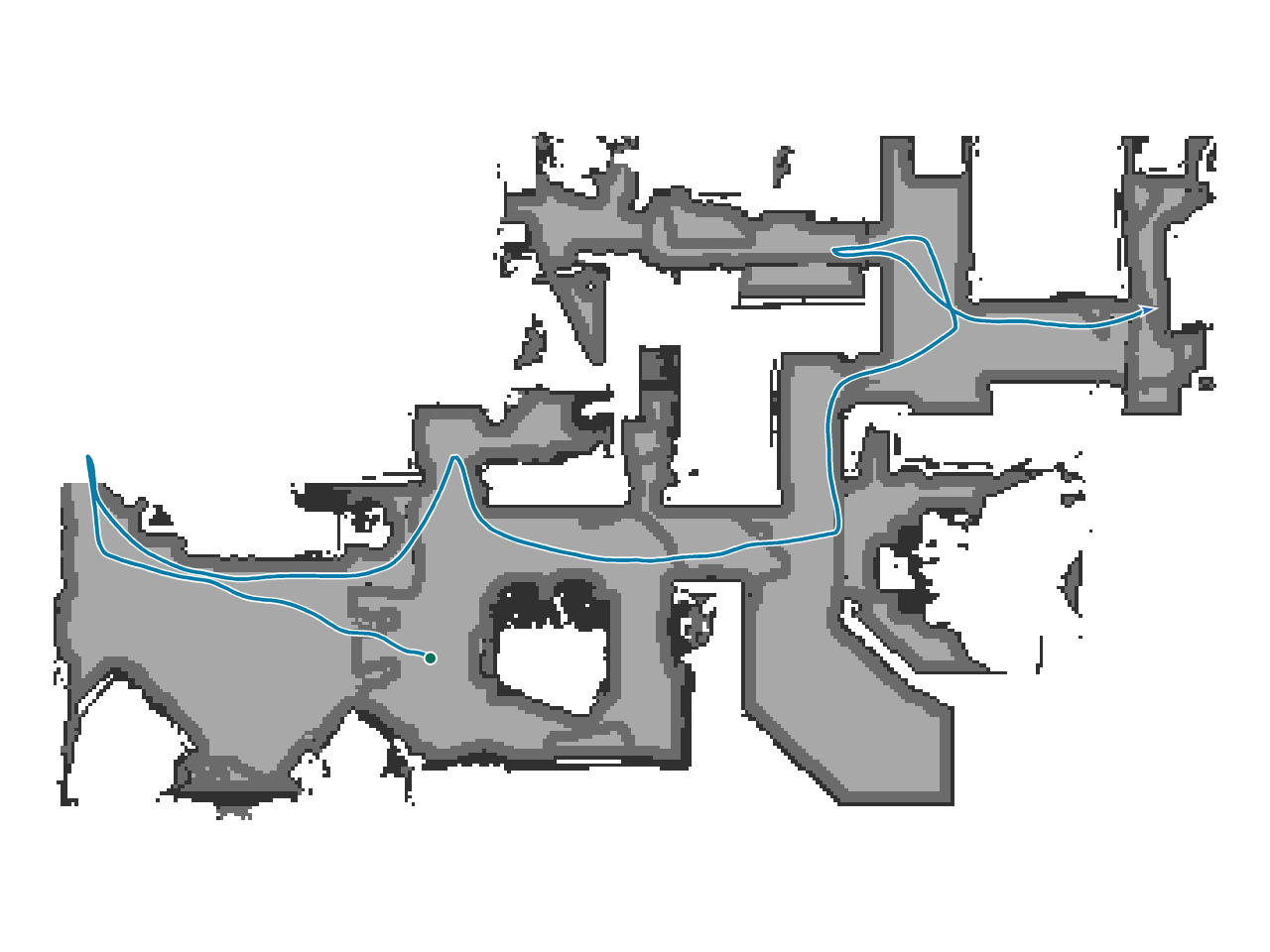}\\
    \small\textbf{(b) Semantic Map}
  \end{minipage}
  \caption{\textbf{3D World and Semantic Map views of the same scene.}
  (a) The reconstructed 3D world preserves furniture and room appearance.
  (b) The Semantic Map interface renders the online navigation costmap,
  showing traversability in explored regions. Both interfaces accept
  navigation targets selected by visual pointing.}
  \label{fig:supplement_spatial_interfaces}
\end{figure}

\paragraph{Semantic Map and 3D View.}
Figure~\ref{fig:supplement_spatial_interfaces} shows the same scene in
the two representations. Semantic Map exposes traversability on the
current floor. The 3D view retains surfaces, appearance, and furniture
layout that can help the agent recognize objects and landmarks. Both
support point navigation. Full also lets the agent change how the
reconstruction is viewed before selecting a target.

\subsection{Full Ablation Results}
Table~\ref{tab:hm3dv2_ablation} reports SR and SPL for all evaluated
configurations. The four-way comparison uses GPT-6.1-Sol. For the
other models, we compare Camera-only and Full.

3DWorld-Nav recasts embodied navigation as a 3D software interaction
task. An agent adjusts the virtual camera to inspect the reconstructed
scene and clicks on the scene to choose where to move. This lets agents
that already excel at 3D software interaction transfer those skills to
navigation. GPT-6.1-Sol, GPT-6.1-Terra, and Kimi 3.1 Pro all improve in
both SR and SPL with the full interface, consistent with this transfer.

\begin{figure}[!b]
  \centering
  \begin{subfigure}[b]{0.31\linewidth}
    \centering
    \includegraphics[width=\linewidth]{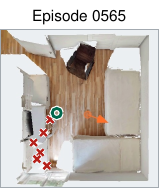}
    \caption{Point selection}
    \label{fig:qwen_objectnav_point_selection}
  \end{subfigure}\hfill
  \begin{subfigure}[b]{0.657\linewidth}
    \centering
    \includegraphics[width=\linewidth]{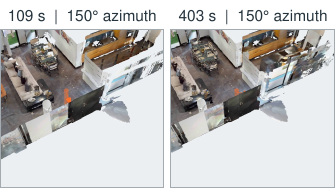}
    \caption{Viewpoint control}
    \label{fig:qwen_objectnav_viewpoint_control}
  \end{subfigure}
  \caption{\textbf{Qwen3.8-27B interaction failures in HM3Dv2 ObjectNav.}
  \subref{fig:qwen_objectnav_point_selection}
  Five clicks yielded blocked goals and one had no valid depth
  (crosses). A click on open floor led to a completed move (circle).
  \subref{fig:qwen_objectnav_viewpoint_control}
  In episode 0520, the agent cycled through the same four azimuths
  with 23 successive $90^\circ$ camera rotations at fixed elevation
  and zoom before timing out.}
  \label{fig:qwen_objectnav_cases}
\end{figure}

The same controls can make navigation harder for agents that struggle
to use them. Figure~\ref{fig:qwen_objectnav_cases} shows two Full
episodes in which Qwen3.8-27B had difficulty selecting reachable
destinations or adjusting the viewpoint effectively. These added
interaction demands may help explain why its SR and SPL both decline
relative to Camera-only.

\begin{table}[t]
\centering
\caption{\textbf{Spatial-interface ablations on HM3Dv2 ObjectNav.}
  Bold numbers mark the best configuration within each model.
  GPT-6.1-Sol/Terra use low reasoning and \texttt{fast} inference
  (1,000 episodes); Kimi 3.1 Pro uses low reasoning and \texttt{highspeed}.
  $n$ denotes episodes per variant for Kimi and Qwen3.8-27B.}
\label{tab:hm3dv2_ablation}
\small
\begin{tabularx}{\linewidth}{>{\raggedright\arraybackslash}Xrr}
\toprule
Configuration & SR $\uparrow$ & SPL $\uparrow$ \\
\midrule
\multicolumn{3}{l}{\textit{GPT-6.1-Sol}} \\
w/o 3D World & 85.70 & 48.50 \\
Semantic Map & 86.10 & 48.14 \\
Fixed 3D Views & 88.10 & 48.75 \\
\textbf{Full} & \textbf{89.70} & \textbf{49.27} \\
\midrule
\multicolumn{3}{l}{\textit{GPT-6.1-Terra}} \\
w/o 3D World & 81.70 & 45.71 \\
\textbf{Full} & \textbf{85.30} & \textbf{47.31} \\
\midrule
\multicolumn{3}{l}{\textit{Kimi 3.1 Pro}} \\
w/o 3D World ($n=100$) & 72.00 & 38.86 \\
\textbf{Full ($\boldsymbol{n=100}$)} & \textbf{77.00} & \textbf{42.89} \\
\midrule
\multicolumn{3}{l}{\textit{Qwen3.8-27B}} \\
w/o 3D World ($n=100$) & \textbf{53.00} & \textbf{27.98} \\
\textbf{Full ($\boldsymbol{n=100}$)} & 49.00 & 21.72 \\
\bottomrule
\end{tabularx}
\end{table}

\section{Qualitative Analysis}
\label{app:qualitative}

\subsection{Viewpoint Control Examples}
\label{app:viewpoint_control_examples}

\begin{figure}[t]
  \centering
  \includegraphics[width=\columnwidth]{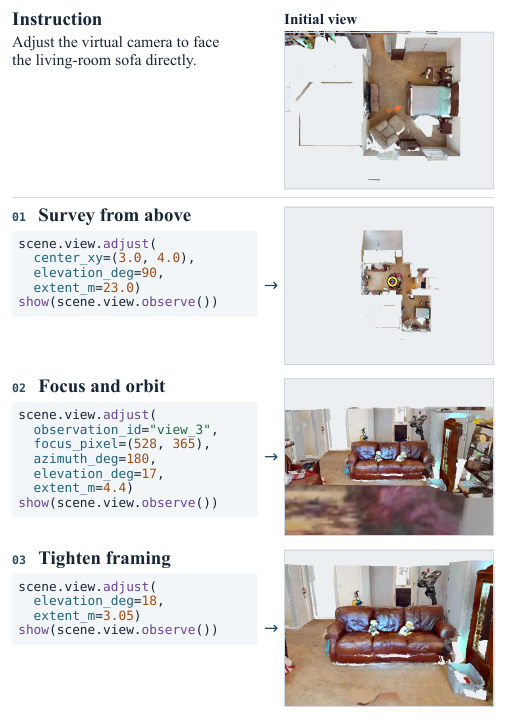}
  \caption{\textbf{Agent-controlled virtual inspection with GPT+Codex.}
  For the sofa-facing task, the agent surveys the reconstruction, selects
  a visual focus, orbits to a frontal view, and refines framing through SDK calls.}
  \label{fig:viewpoint_adjustment_gpt}
\end{figure}

Figure~\ref{fig:viewpoint_adjustment_gpt} shows GPT+Codex performing the
same sofa-facing task as Kimi 3.1 Pro in Fig.~\ref{fig:viewpoint_adjustment}.
GPT+Codex first surveys the environment from above, then selects a pixel
to focus on the sofa, orbits to a front-facing view, and tightens the
framing.

\subsection{Kimi 3.1 Pro Trajectory Comparisons}
\label{app:kimi_trajectories}

\begin{figure*}[t]
  \centering
  \includegraphics[width=\textwidth]{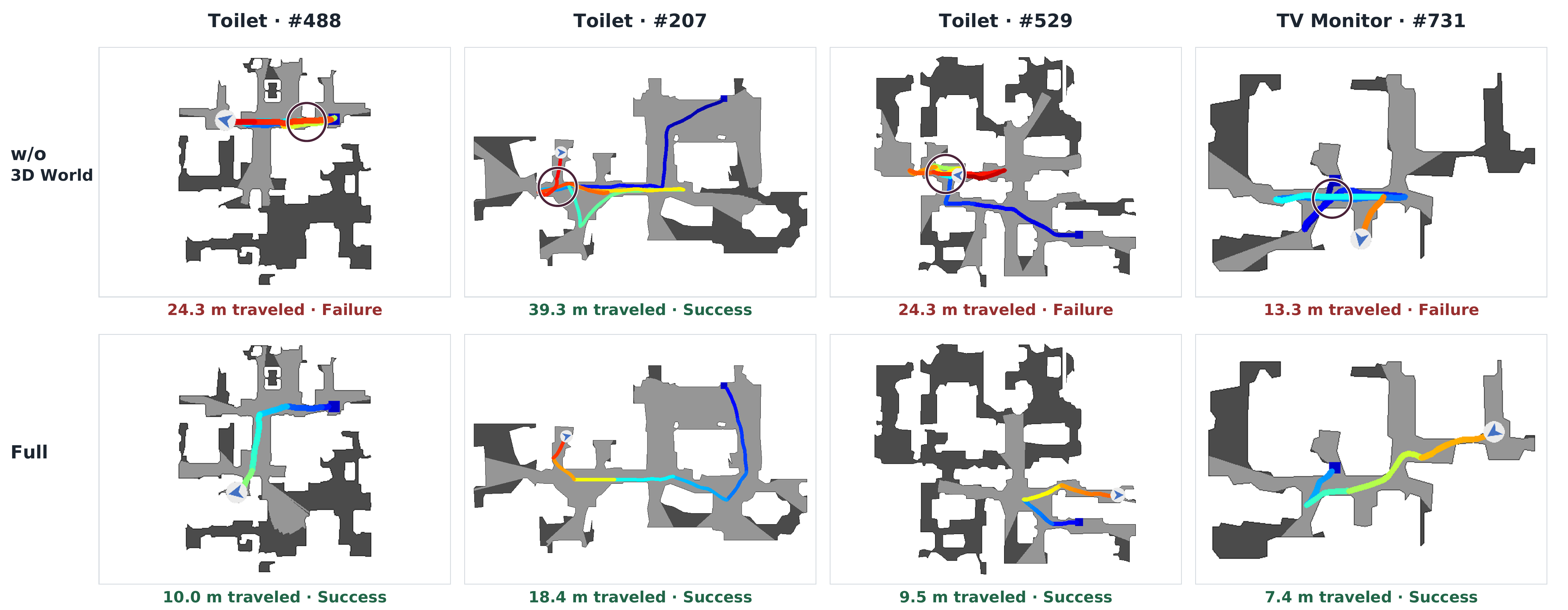}
  \caption{\textbf{Paired Kimi 3.1 Pro trajectories on four selected HM3Dv2 episodes.}
  The top row shows w/o 3D World (camera-only) and the bottom row shows Full.
  Colored paths show robot trajectories, with travel distance and outcome
  reported for each run. Full reaches the goal in all four cases, and the
  camera-only variant succeeds in one. The reconstructed 3D world helps
  the agent reason about the overall scene layout and choose more direct
  routes. Circles mark areas of repeated backtracking.}
  \label{fig:kimi_trajectories}
\end{figure*}

Figure~\ref{fig:kimi_trajectories} presents four paired
HM3Dv2 ObjectNav episodes with Kimi 3.1 Pro, including the detailed
case in Figure~\ref{fig:kimi_case}. In these selected
examples, the camera-only agent often revisits previously explored
regions or backtracks near intersections, whereas the full interface
follows more direct routes. The full interface reaches the goal in
all four cases, while the camera-only variant succeeds in one.
These trajectories provide further qualitative illustrations of the
local-search behavior discussed in Sec.~\ref{sec:experiments:qualitative}.

\subsection{Long-Horizon Scene Exploration}
\label{app:long_horizon_cases}

We compare 3DWorld-Nav with SuperNav on open-ended floor exploration.
Both methods use GPT-6.1-Sol in Fast mode with low reasoning effort.
For all 38 floors, we recorded the trajectories of both methods and the
time and location of their region submissions. We also recorded manual
assessments and the reasons for failed runs. Interactive replays of both
methods on all 38 floors are available on the
\href{https://alexhf825.github.io/world-as-interface/exploration/}{project page}.

\paragraph{Scene Selection.}
We selected 38 floors from the HM3Dv2 validation split for paired
long-horizon exploration. We prioritized floors with large connected
navigable areas, estimated from the navigation mesh. For each
comparison, 3DWorld-Nav and SuperNav used the same floor and starting
pose specification. Figure~\ref{fig:long_horizon} illustrates a
residence, exhibition spaces, and rooms with similar appearances.

\paragraph{Agent Instructions.}
3DWorld-Nav follows the shared navigation instructions in
Appendix~\ref{app:instructions:AGENTS}, and SuperNav follows its native
navigation instructions. Both agents receive the following task prompt.

\begin{quote}
Explore this floor thoroughly. Before submitting a new area, cross its
doorway or boundary and move clearly inside. Do not submit from the
doorway or an adjacent area; seeing inside does not count. Use
\texttt{submit\_region} to report each area once. Passing through visited
areas is allowed. Correct or withdraw earlier submissions by ID when
needed. Stop when you believe the floor is fully explored.
\end{quote}

\paragraph{Region Submission.}
Both agents use the evaluation tool \texttt{submit\_region} to register
an area by providing a name and an optional description. The evaluator
records the robot's pose at submission as the region anchor and returns
an ID such as \texttt{R1}. The agent can correct a submission by
providing its \texttt{submission\_id} with an updated name or description.
Corrections retain the original anchor. To withdraw a submission, the
agent provides its ID and sets \texttt{retract=true}. The tool returns
a receipt with the ID, revision, and status.

\paragraph{Motion Execution.}
To compare wall-clock runtimes at matched robot speeds, we adapted
SuperNav's low-level PointNav executor. The original executor applied
discrete motion actions instantaneously. Our adapter divides each
action into collision-checked substeps and paces motion toward each
goal in real time using the same nominal linear and angular speeds as
3DWorld-Nav.

\begin{table}[!b]
\centering
\caption{\textbf{Manual review of long-horizon exploration.}
  Both methods ran on the same 38 floors. Failure types count runs and can
  overlap. Mean coverage is reported as a percentage.}
\label{tab:long_horizon_summary}
\footnotesize
\setlength{\tabcolsep}{4pt}
\begin{tabular}{@{}lcccc@{}}
\toprule
Method & Passed & \shortstack{Mean\\coverage} &
\shortstack{Incomplete\\exploration} & \shortstack{Region\\confusion} \\
\midrule
3DWorld-Nav & 32 & 97.26 & 6 & 0 \\
SuperNav & 12 & 87.88 & 24 & 4 \\
\bottomrule
\end{tabular}
\end{table}

\paragraph{Manual Review.}
Open areas often lack clear boundaries, so we manually reviewed the
trajectories alongside the region submissions. For areas with clear
boundaries, we checked that the robot entered before reporting the area.
Where a boundary was ambiguous, we accepted a submission if the recorded
robot pose was inside or sufficiently close to the described area, as
judged from the trajectory and the scene layout. A run passed when the
robot visited and correctly reported each distinct reachable area once.
On returning to a previously reported area, an agent may forget its
earlier visit or mistake the area for a new one and report it again. An
agent may also confuse two distinct areas, removing a valid report for
one area and registering the other in its place. We count each such error
that remains at the end of the run as one instance of region confusion.
Any such error causes the run to fail. These errors can reflect difficulty
recognizing revisited places
and remembering their spatial relationships during long-horizon exploration.

Table~\ref{tab:long_horizon_summary} summarizes the manual verdicts and
counts runs with each type of failure.
Both methods passed on 12 floors, only 3DWorld-Nav passed on 20 floors,
and both failed on six. The most common failure was leaving reachable
areas unexplored.
We also measured visible area by replaying the recorded trajectories in
Habitat. For each floor, we used rendered panoramic depth to identify
visible cells in the floor's NavMesh slice, restricted to the connected
component containing the start. Coverage is the fraction of these cells
seen at least once. Table~\ref{tab:long_horizon_summary} reports the mean
across the 38 floors. 3DWorld-Nav had higher coverage on 35 floors.
Overall, 3DWorld-Nav explored the floors more completely and made fewer
region confusion errors than SuperNav. These results show that the
advantages of 3DWorld-Nav extend to more complex, long-horizon,
open-ended tasks.

\section{Runtime and Cost}
\label{app:runtime}

3DWorld-Nav achieves strong task performance across the four main
benchmarks (Sec.~\ref{sec:experiments:main}). To further compare system
latency and cost, we select the competing agentic navigation methods
with the lowest Avg.~Rank in each main results table. We consider
methods whose foundation-model agents choose and invoke navigation
tools. This gives NavGPT-3 on RxR-CE and HM-EQA and NavHarness on
GOAT-Bench. On HM3Dv2, we include both SuperNav and NavGPT-3, which
tie at an Avg.~Rank of 6.00.

We randomly sampled 30 successful cases per benchmark for runtime testing.
Within each benchmark, all methods use GPT-6.1-Sol with low reasoning
effort for high-level decisions under the same inference mode.
Table~\ref{tab:runtime} summarizes the runtime and cost measurements.
For the baselines, we estimate travel time from the distance covered by
discrete motion actions at the same nominal speed as 3DWorld-Nav and
add it to the measured agent time.
We measure model wait at the client, including network and model-service
latency, and compute API-equivalent cost from recorded token usage at
each run's inference tier.

\begin{table}[t]
\centering
\caption{\textbf{Agent runtime, API-equivalent cost, and VRAM.}
  We report mean model wait (s/call). Model calls (count), runtime (s),
  API cost (USD), and peak VRAM (GiB) are averaged per episode.
  VRAM covers locally deployed components, such as models and
  reconstruction, and excludes the simulator and remote inference.
  Bold marks the lowest value for each metric within a benchmark.}
\label{tab:runtime}
\footnotesize
\setlength{\tabcolsep}{2pt}
\begin{tabularx}{\linewidth}{c>{\raggedright\arraybackslash}Xrrrrr}
\toprule
Benchmark & Method & \shortstack[r]{Model\\calls $\downarrow$} &
\shortstack[r]{Model\\wait $\downarrow$} &
Runtime $\downarrow$ &
\shortstack[r]{API\\cost $\downarrow$} &
VRAM $\downarrow$ \\
\midrule
\multirow{3}{*}{HM3Dv2} & SuperNav & 13.80 & 5.18
 & 141.98 & 1.018 & \textbf{0.00} \\
 & NavGPT-3 & \textbf{8.60} & \textbf{2.68}
 & 107.23 & \textbf{0.116} & 18.05 \\
 & \textbf{Ours} & 13.20 & 3.06
 & \textbf{103.89} & 0.200 & 3.93 \\
\midrule
\multirow{2}{*}{RxR-CE} & NavGPT-3 & 21.00 & \textbf{3.53}
 & 276.61 & \textbf{0.096} & 18.08 \\
 & \textbf{Ours} & \textbf{13.33}
 & 6.40 & \textbf{166.91}
 & 0.114 & \textbf{4.45} \\
\midrule
\multirow{2}{*}{GOAT-Bench} & NavHarness & 90.67 & \textbf{3.87}
 & 579.32 & 1.280 & \textbf{0.00} \\
 & \textbf{Ours} & \textbf{32.67}
 & 4.95 & \textbf{332.49}
 & \textbf{0.498} & 3.52 \\
\midrule
\multirow{2}{*}{HM-EQA} & NavGPT-3 & 17.40 & \textbf{2.28}
 & 238.01 & \textbf{0.131} & 18.06 \\
 & \textbf{Ours} & \textbf{13.60}
 & 2.91 & \textbf{118.10}
 & 0.203 & \textbf{3.31} \\
\bottomrule
\end{tabularx}
\end{table}

Across the four benchmarks, 3DWorld-Nav combines strong task performance
with favorable runtime and cost. Our training-free design reuses a
pretrained frontier agent and changes only how it interacts with the world.
The agent directly composes observation and navigation operations
through the interactive 3D world, keeping the inference workflow simple.

\clearpage
\iftoggle{cvprfinal}{}{%
  \edef\failurefirstline{\number\numexpr\value{linenumber}+1\relax}}
\twocolumn[{%
\noindent\begin{minipage}[t]{\columnwidth}
\vspace{0pt}
\iftoggle{cvprfinal}{}{\internallinenumbers[\failurefirstline]}
\section{HM3Dv2 Failure Analysis}
\label{app:hm3dv2_failure_analysis}

We manually reviewed all 103 failed episodes from the Full HM3Dv2 evaluation
(89.70\% SR) and grouped them into two broad categories,
\textbf{dataset-related issues} and \textbf{system-related issues}
(Figure~\ref{fig:hm3dv2_failure_taxonomy}).
For each episode shown in Figure~\ref{fig:hm3dv2_failure_annotations}, we use the
final frame saved by the front-facing camera at episode termination.

\paragraph{Dataset-related issues.}
This group comprises 49 episodes across three categories.
(i) Instance annotation issues are shown in
Figure~\ref{fig:hm3dv2_failure_annotations}\subref{fig:hm3dv2_failure_annotations_missing}.
The agent pointed to a candidate target
(marked by red dots) and stopped after measuring a distance of at most
1\,m to one of those points. On manual review, we judged these to be
reasonable stopping positions for the requested object category.
The benchmark scored the episodes as failures because the selected
instances were absent from the valid goal annotations.
(ii) The four cases with viewpoint annotation issues are shown in
Figure~\ref{fig:hm3dv2_failure_annotations}\subref{fig:hm3dv2_failure_annotations_viewpoint}.
We select two of these episodes, \#0213 (TV monitor) and \#0070 (plant), for
closer inspection (Figure~\ref{fig:hm3dv2_viewpoint_coverage}). The annotated targets were clearly
visible from the stopping positions, with measured distances of 0.97\,m and
0.82\,m to their surfaces, respectively. The geodesic distances
to the nearest valid goal viewpoints were 32.6\,cm and 27.1\,cm, both beyond
the 20\,cm success threshold. These cases reveal gaps in viewpoint coverage
at stopping positions that are close to the target and offer a clear view of it.
(iii) Scene scan quality issues are shown in
Figure~\ref{fig:hm3dv2_failure_annotations}\subref{fig:hm3dv2_failure_geometry}.
Scan defects, such as gaps in stair geometry, and limitations of the
navigation mesh made some routes impassable or difficult to traverse.
After repeated attempts to navigate through the affected areas failed,
the agent ended these episodes by issuing a stop command.

\paragraph{System-related issues.}
This group comprises 54 episodes across three categories.
(i) Object identification errors account for 29 episodes. Based on our manual
review, we classified 22 cases as clear identification errors
(Figure~\ref{fig:hm3dv2_failure_annotations}\subref{fig:hm3dv2_failure_identification}).
The other seven involved objects whose membership in the requested category
was ambiguous
(Figure~\ref{fig:hm3dv2_failure_annotations}\subref{fig:hm3dv2_failure_ambiguous}).
(ii) The time limit affected 23 episodes
(Figure~\ref{fig:hm3dv2_failure_annotations}\subref{fig:hm3dv2_failure_time}).
The system automatically terminated some episodes at the 500-s limit, before
the agent found the target or completed its final approach. For example, the
target toilet was already in view in episode \#0529 when the agent ran out of
time before completing its approach. In other cases,
the agent judged that little time remained, stopped on its own, and reported
that it had not found the target.
(iii) Occasional navigation errors accounted for the remaining two episodes,
both involving stair traversal
(Figure~\ref{fig:hm3dv2_failure_annotations}\subref{fig:hm3dv2_failure_traversal}).
\end{minipage}%
\hfill%
\begin{minipage}[t]{\columnwidth}
\vspace{0pt}
\captionsetup{hypcap=false}
  \centering
  \includegraphics[width=\linewidth]{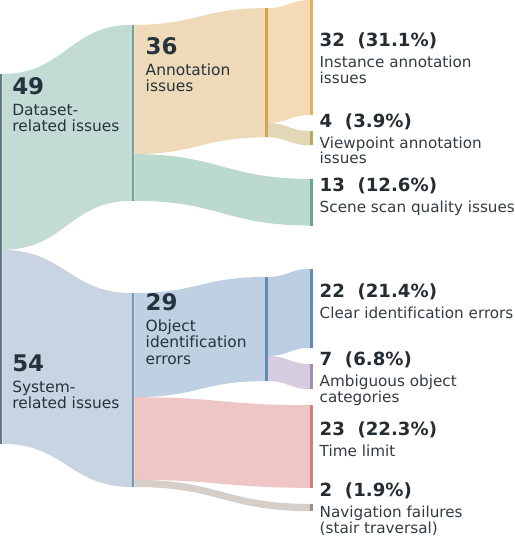}
  \captionof{figure}{\textbf{Breakdown of the 103 HM3Dv2 failures.}}
  \label{fig:hm3dv2_failure_taxonomy}
\par\bigskip
  \centering
  \includegraphics[width=\linewidth]{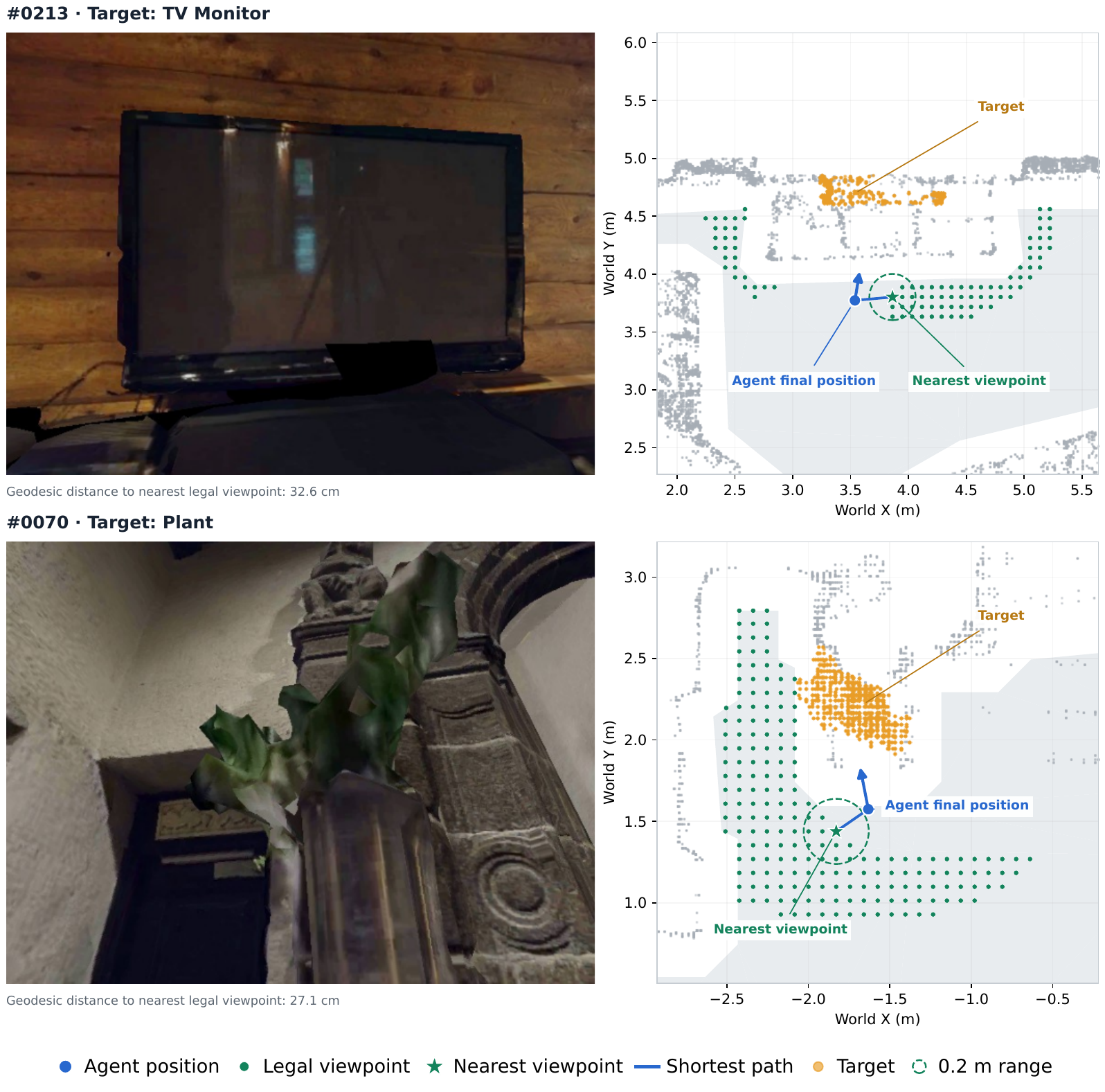}
  \captionof{figure}{\textbf{Gaps in goal viewpoint coverage.} The final camera frames
  (left) show the targets from the stopping positions. The maps (right) mark
  the annotated viewpoints and the shortest path from each stopping position
  to its nearest valid viewpoint.}
  \label{fig:hm3dv2_viewpoint_coverage}
\end{minipage}\par
}]

\onecolumn
\captionsetup[subfigure]{justification=raggedright,singlelinecheck=false}

\begin{figure}[t]
  \raggedright
  \begin{subfigure}{\textwidth}
    \raggedright
    \includegraphics[trim=8bp 0bp 8bp 30bp,clip,width=\linewidth]{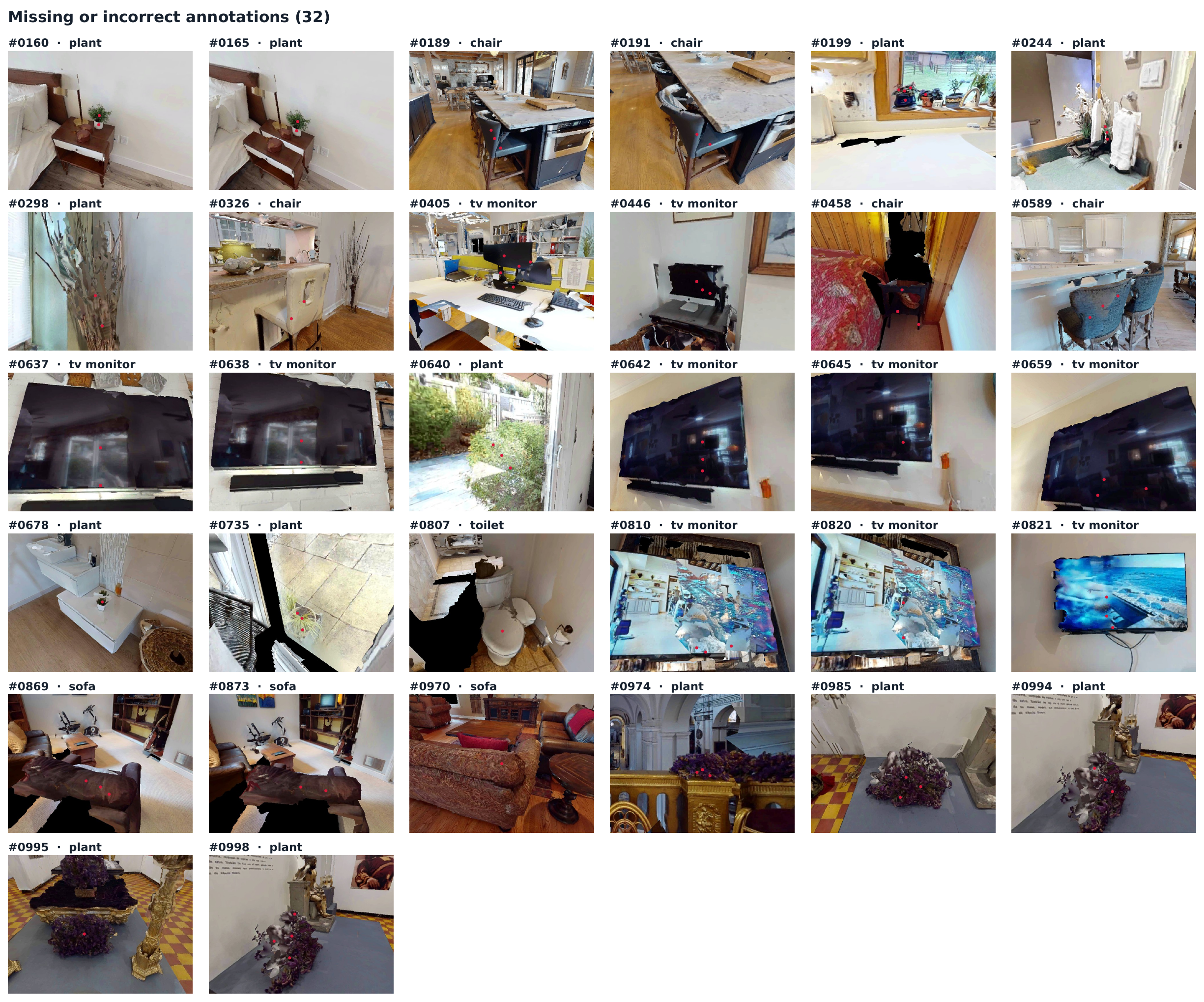}
    \caption{Instance annotation issues (32 cases)}
    \label{fig:hm3dv2_failure_annotations_missing}
  \end{subfigure}\par\smallskip
  \begin{subfigure}{\textwidth}
    \raggedright
    \includegraphics[trim=8bp 0bp 8bp 30bp,clip,width=0.662069\linewidth]{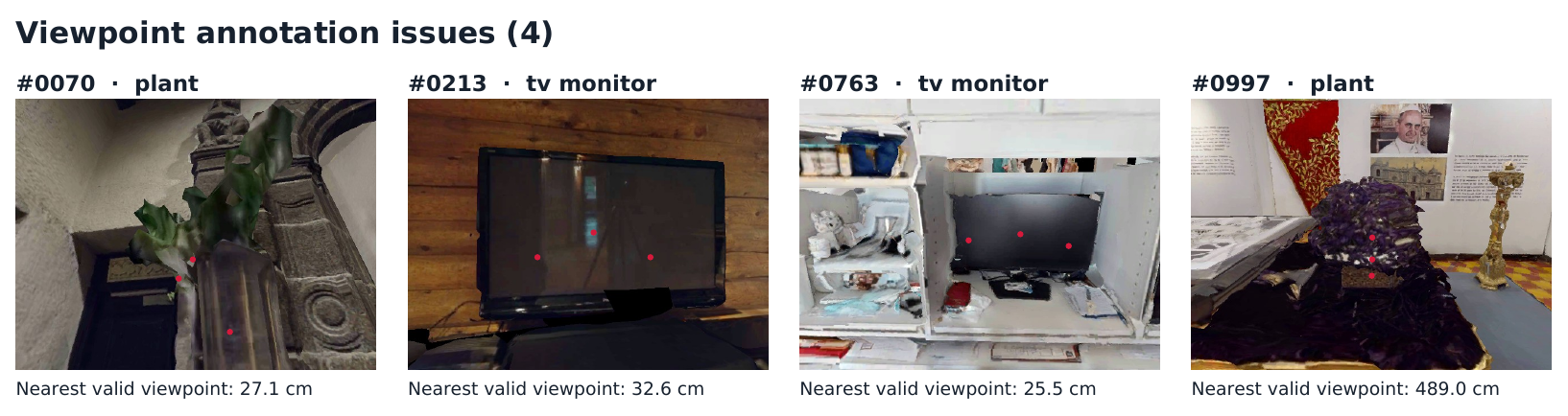}
    \caption{Viewpoint annotation issues (4 cases)}
    \label{fig:hm3dv2_failure_annotations_viewpoint}
  \end{subfigure}\par\smallskip
  \caption{\textbf{HM3Dv2 failure cases.} (a) Missing instance annotations
  (32 episodes). (b) Viewpoint annotation issues (4 episodes). Red dots mark
  the points the agent selected to indicate the target.}
  \label{fig:hm3dv2_failure_annotations}
\end{figure}
\clearpage

\begin{figure}[t]
  \ContinuedFloat
  \raggedright
  \begin{subfigure}{\textwidth}
    \raggedright
    \includegraphics[trim=8bp 0bp 8bp 30bp,clip,width=\linewidth]{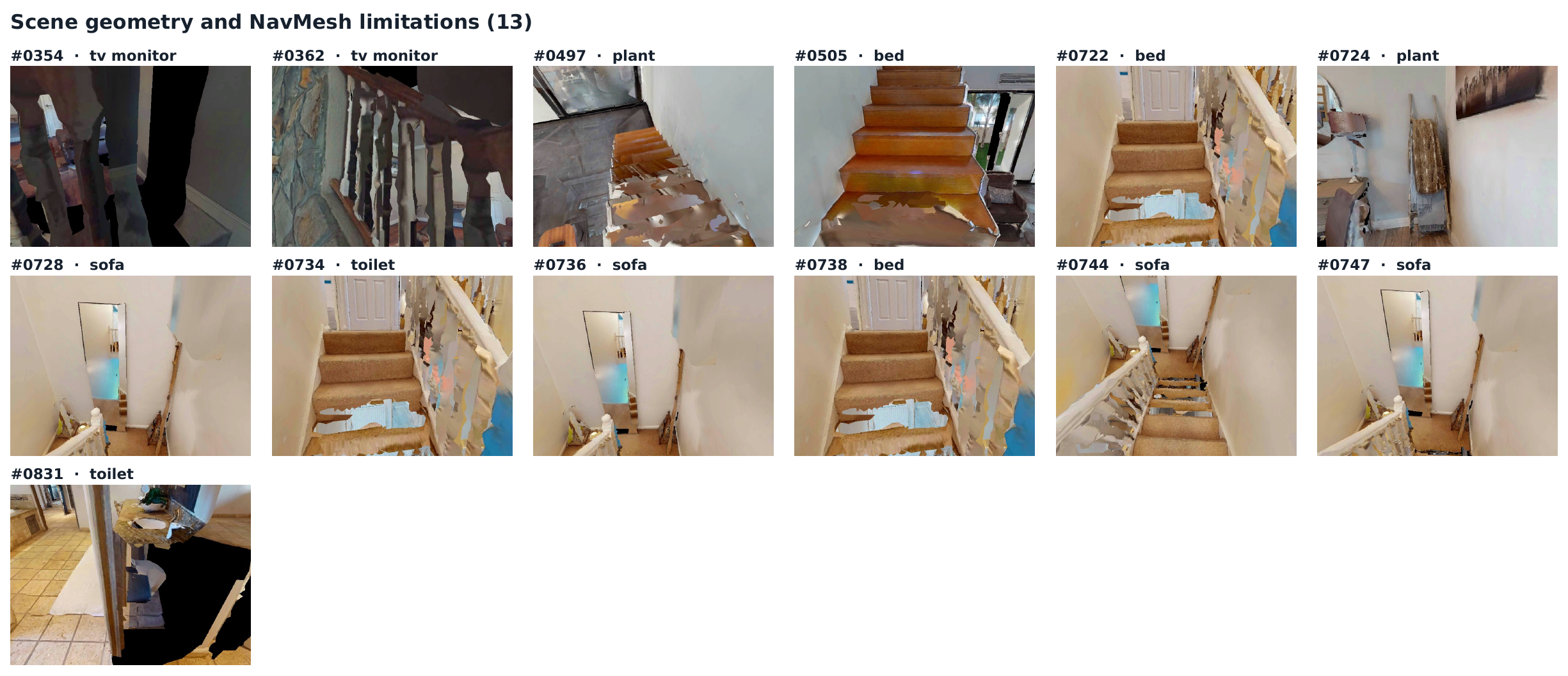}
    \caption{Scene scan quality issues (13 cases)}
    \label{fig:hm3dv2_failure_geometry}
  \end{subfigure}\par\smallskip
  \begin{subfigure}{\textwidth}
    \raggedright
    \includegraphics[trim=8bp 0bp 8bp 30bp,clip,width=\linewidth]{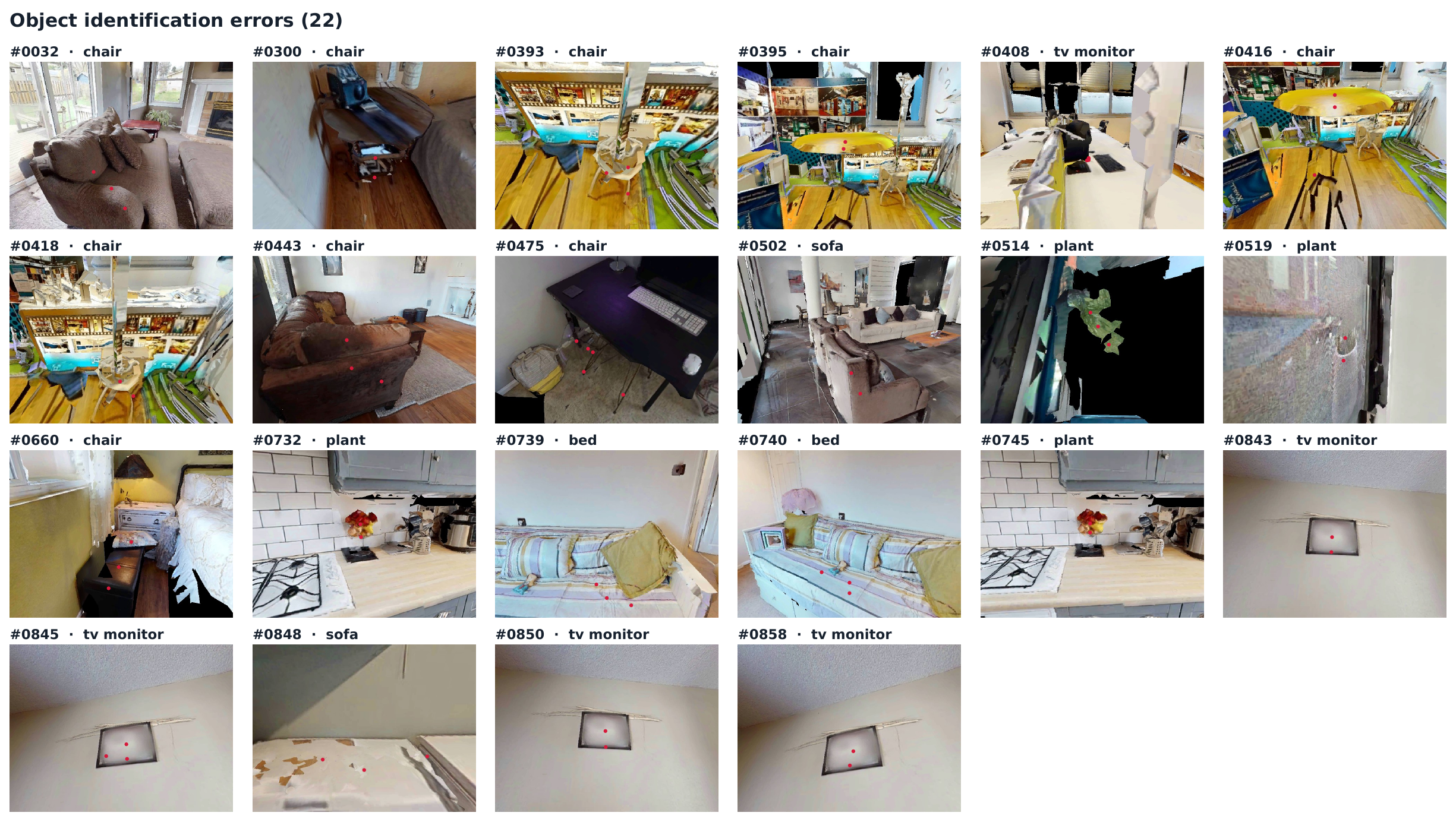}
    \caption{Clear identification errors (22 cases)}
    \label{fig:hm3dv2_failure_identification}
  \end{subfigure}\par\smallskip
  \caption{\textbf{HM3Dv2 failure cases (continued).}
  (c) Scene scan quality issues (13 episodes).
  (d) Clear identification errors (22 episodes).
  Where shown, red dots mark the points the agent selected to indicate the target.}
  \label{fig:hm3dv2_failure_geometry_identification}
\end{figure}
\clearpage

\begin{figure}[t]
  \ContinuedFloat
  \raggedright
  \begin{subfigure}{\textwidth}
    \raggedright
    \includegraphics[trim=8bp 0bp 8bp 30bp,clip,width=\linewidth]{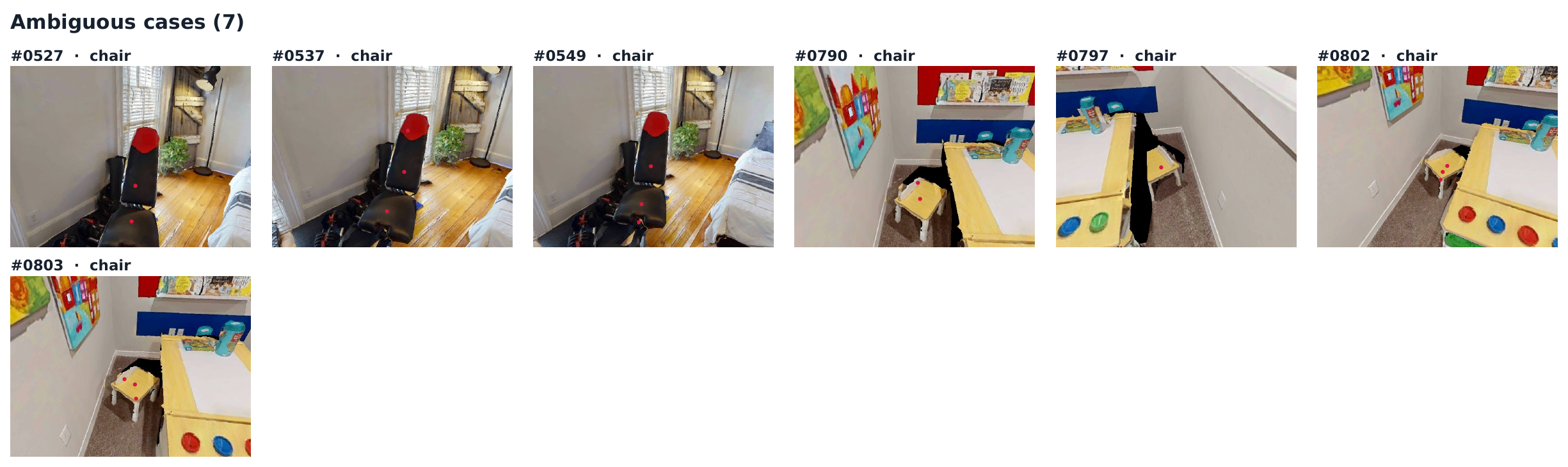}
    \caption{Ambiguous object categories (7 cases)}
    \label{fig:hm3dv2_failure_ambiguous}
  \end{subfigure}\par\smallskip
  \begin{subfigure}{\textwidth}
    \raggedright
    \includegraphics[trim=8bp 0bp 8bp 30bp,clip,width=\linewidth]{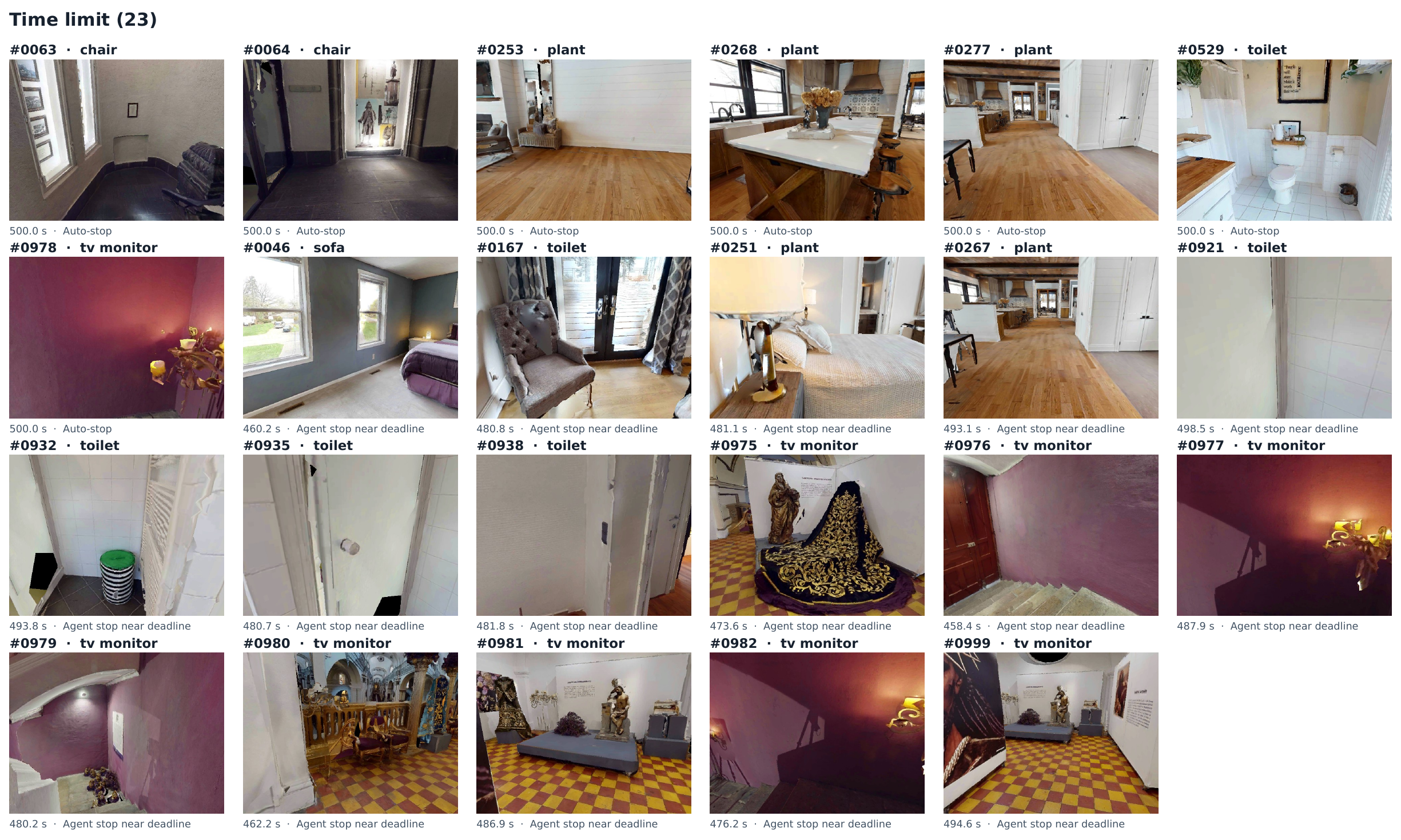}
    \caption{Time limit (23 cases)}
    \label{fig:hm3dv2_failure_time}
  \end{subfigure}\par\smallskip
  \begin{subfigure}{\textwidth}
    \raggedright
    \includegraphics[trim=8bp 0bp 8bp 30bp,clip,width=0.324138\linewidth]{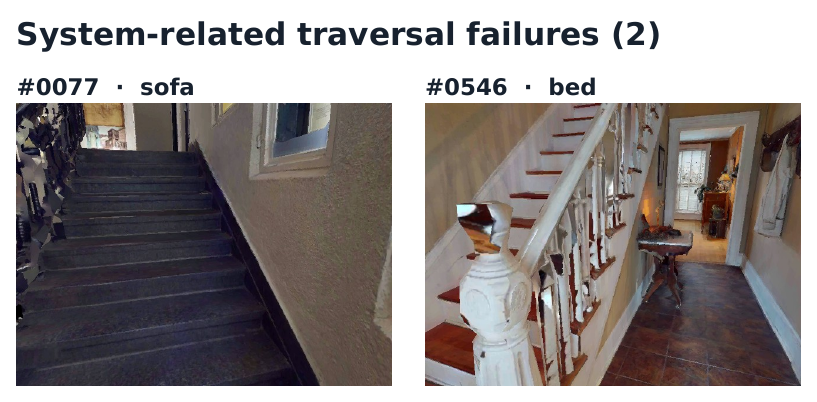}
    \caption{Navigation failures (stair traversal, 2 cases)}
    \label{fig:hm3dv2_failure_traversal}
  \end{subfigure}\par\smallskip
  \caption{\textbf{HM3Dv2 failure cases (continued).}
  (e) Ambiguous object categories (7 episodes).
  (f) Time limit (23 episodes), including seven automatic timeouts and 16
  agent-submitted stops near the limit.
  (g) Navigation failures during stair traversal (2 episodes).
  Where shown, red dots mark the points the agent selected to indicate the target.}
  \label{fig:hm3dv2_failure_time_traversal}
\end{figure}
\clearpage

\end{document}